\pdfoutput=1
\PassOptionsToPackage{hyperfootnotes=false}{hyperref}
\RequirePackage{float}
\documentclass[a4paper,fleqn]{cas-sc}
\usepackage[numbers,sort&compress]{natbib}
\usepackage{bm}
\usepackage{placeins}
\IfFileExists{stix.sty}{}{\usepackage{lmodern}}

\renewcommand{\ttdefault}{lmtt}
\newcommand{\suppfigref}[1]{\hyperlink{si.fig.#1}{\ref*{fig:S#1}}}
\newcommand{\supptabref}[1]{\hyperlink{si.tab.#1}{S#1}}
\newtheorem{proposition}{Proposition}
\newcommand{\sd}[2]{\ensuremath{#1\mathbin{\pm}#2}}
\ExplSyntaxOn
\cs_set:Npn \__first_footerline: { \group_begin: \small\sffamily Y.~Shen~et~al. \quad \rmfamily\itshape  \group_end: }
\ExplSyntaxOff
\begin{document}
\hypersetup{pdftitle={Mitigating parameter-induced uncertainty in autoencoder-based anomaly explanation},pdfauthor={Yafei Shen, Yaning Liu, Zhechen Zhang and Ling Yang},pdfsubject={Anomaly explanation and feature localization},hidelinks}
% Bookmarks are enabled for the article.
\renewcommand{\printorcid}{}
\def\floatpagepagefraction{1}
\def\textpagefraction{.001}
\shorttitle{Uncertainty in autoencoder-based anomaly explanation}
\shortauthors{Y. Shen et~al.}
\title[mode=title]{Mitigating parameter-induced uncertainty in autoencoder-based anomaly explanation}
\author[1]{Yafei Shen}
\author[1]{Yaning Liu}
\author[1]{Zhechen Zhang}
\author[1]{Ling Yang}
\cormark[1]
\ead{lyang@suda.edu.cn}
\affiliation[1]{organization={School of Mathematical Sciences, Soochow University},
city={Suzhou},postcode={215006},state={Jiangsu},country={China}}
\cortext[cor1]{Corresponding author.}
\begin{abstract}
With the widespread application of autoencoders in anomaly detection, providing reliable explanations for detected anomalies has become increasingly important for enhancing the credibility and practical utility of anomaly detection results. Most existing explanation methods rely on the learned parameters of autoencoders to quantify the contribution of individual features to an anomaly. However, in the presence of inherent noise in training data, different parameter configurations can achieve comparable reconstruction performance, introducing uncertainty into anomaly explanations. In this study, we investigate the influence of parameter freedom on autoencoder-based anomaly explanation and propose a Gaussian noise augmentation strategy to mitigate its effects. We first theoretically demonstrate that the freedom in the learned reconstruction function can cause perturbations in anomalous features to propagate to normal features, leading to the misidentification of anomalous attributes. To address this issue, we augment the training set with Gaussian-perturbed copies of selected observations and train the autoencoder to reconstruct both the original and perturbed observations. We further establish a theoretical connection between Gaussian augmentation and the regularization of the reconstruction residual Jacobian, revealing how the proposed strategy constrains the response of the autoencoder to input perturbations. Experiments on synthetic and real-world datasets demonstrate that the proposed strategy can reduce cross-feature error propagation and improve the stability of anomaly explanations across independent training runs. The results further reveal the relationship between explanation stability and localization accuracy, providing insights into the development of reliable autoencoder-based anomaly explanation methods.
\end{abstract}
% CAS places the keywords in a zero-width overlay to the left of the abstract.
\ExplSyntaxOn
\box_gset_wd:Nn \g_stm_key_box { 0pt }
\ExplSyntaxOff
\maketitle
% CAS v2.4 constructs an abbreviated author string at title rendering.
\hypersetup{pdfauthor={Yafei Shen, Yaning Liu, Zhechen Zhang and Ling Yang},pdfsubject={Anomaly explanation and feature localization}}

\section{Introduction}\label{sec:introduction}
In a multivariate system, an abnormality may manifest itself as a change in the relationship among several variables, even when each variable remains within its normal range. For example, two sensors monitoring the same process may give readings that are individually plausible but inconsistent with each other. Identifying such observations is an important problem in anomaly detection~\cite{pang2020deep}. Once an anomaly has been detected, a further question arises as to which measurements account for the discrepancy.

Autoencoders (AEs) have been widely used to detect anomalies by learning the relationships among features in normal data. An AE reconstructs an observation from its latent representation, and the discrepancy between the observation and its reconstruction provides a measure of abnormality. A straightforward way to explain an anomaly is to examine the reconstruction error of each feature. However, the AE may use information from several input features to reconstruct a given output. Consequently, a change in one input can give rise to a large reconstruction error in an unchanged feature.

An additional difficulty arises from the way the AE learns these relationships. Consider two sensors whose readings coincide under normal conditions. An AE that uses a weighted mean of the readings to reconstruct both outputs fits the normal observations exactly, irrespective of which sensor receives the greater weight. The training observations provide no information for choosing between these solutions. If the readings subsequently differ, the sensor with the smaller weight has the larger reconstruction error. As we show in Section~\ref{sec:theoretical_analysis}, two such AEs can rank the individual errors in opposite orders while assigning the same anomaly score to every observation.

An alternative approach assigns the total anomaly score to the input features using an attribution method, such as Shapley values or integrated gradients (IG). These methods evaluate the score at inputs that may deviate from the relationships observed during training. It is therefore important to understand how the training objective constrains the AE in the vicinity of the normal data and how this affects the resulting explanations.

In this study, we propose a Gaussian data augmentation (GA) method for AE-based anomaly explanation. We perturb a randomly selected subset of the training observations and train the AE to reconstruct both the original observations and their perturbed copies. Each copy serves as its own reconstruction target. This procedure provides information about the response of the AE to deviations from the normal relationships among features. The trained AE can be used directly with existing explanation methods.

\begin{samepage}
\noindent The main contributions of this study are as follows.
\begin{itemize}
\item We characterize how a change in one input propagates to the reconstruction errors of other features. We distinguish the resulting uncertainty in residual rankings from that in attributions of the total anomaly score.
\item We derive a second-order expansion of the expected reconstruction loss under GA. The expansion relates the effect of noise to the Jacobian of the reconstruction residual and identifies an additional curvature term when reconstruction is imperfect.
\item We evaluate five explanation methods on synthetic and real-world datasets. By comparing GA with conventional training and with duplication of the same observations, we assess the contribution of the perturbations to localization accuracy and agreement across training runs.
\end{itemize}
\end{samepage}

\section{Related work}\label{sec:related_work}
\subsection{Featurewise reconstruction errors}
An undercomplete AE learns dependencies among features by reconstructing each observation from a lower-dimensional representation. Variational AEs further specify a probability distribution for the latent variables~\cite{kingma2013auto}. When the anomaly score is the sum of squared reconstruction errors, the contribution of each output to the score can be obtained in a single forward pass. Holly et al.~\cite{holly2022cooling}, for example, used individual reconstruction errors to localize faults in industrial cooling systems. The usefulness of this approach for fault localization depends on the extent to which the outputs with large errors correspond to the affected inputs.

\subsection{Attribution of anomaly scores to input features}
Several methods explain an anomaly by quantifying the sensitivity of its score to changes in the input. GEE uses the gradient of the anomaly score to identify anomalous features in network traffic~\cite{nguyen2019gee}. IG integrates each partial derivative along a path from a reference observation to the observation of interest~\cite{sundararajan2017axiomatic}. Other methods evaluate the change in the score after replacing an individual feature. The choice of replacement can affect the explanation, particularly when the features are correlated. A related issue arises in local surrogate methods such as LIME~\cite{ribeiro2016trust}, for which the fitted surrogate depends on the distribution of the neighboring observations.

Shapley values quantify the contribution of a feature by averaging its marginal contribution over different orders in which the features enter the model~\cite{lundberg2017unified}. Antwarg et al.~\cite{antwarg2020explaining} used Shapley values to identify the input features contributing to large reconstruction errors in individual AE outputs. Here, the quantity of interest is the total squared reconstruction error. We evaluate this score for each subset of features by setting the remaining features to their reference values. This formulation allows us to compare Shapley values and IG for the same score and reference observation.

\subsection{Variability in explanations and the role of perturbations}
The robustness of an explanation has been investigated by perturbing the input~\cite{alvarez2018robustness,dombrowski2019manipulated} or randomizing the parameters of a trained network~\cite{adebayo2018sanity}. Here, we hold the input fixed and examine the explanations obtained by training the AE repeatedly. Different parameter vectors may represent the same reconstruction function. In this case, all the explanation methods considered here give identical results for a fixed reference and evaluation procedure. We are interested in the variability that arises when training yields different reconstruction functions with similar losses.

The effect of training with noisy inputs has long been studied in relation to regularization~\cite{bishop1995training}. A denoising AE learns to recover an original observation from a corrupted input~\cite{vincent2010stacked}, whereas a contractive AE penalizes the Jacobian of the encoder~\cite{rifai2011contractive}. Perturbations have also been used to obtain explanations. SmoothGrad averages gradients over noisy versions of a test observation~\cite{smilkov2017smoothgrad}, and masked training has been studied in the context of acoustic anomaly explanation~\cite{elrashid2026faithful}. In GA, we apply the same perturbation to the training input and its reconstruction target. We examine how this choice affects error propagation and the ability to identify the altered features.

\section{Parameter-induced uncertainty in anomaly explanation}
\label{sec:theoretical_analysis}

We first analyze the effect of a perturbation in a single feature on the reconstruction errors of the individual outputs. We then examine the implications for methods that attribute the total anomaly score to the inputs. We omit boldface when the dimensions of a vector are clear from the context.

\subsection{Problem formulation}
\label{subsec:problem_formulation}

Let $\mathbf{z}\in\mathbb{R}^{n}$ be an observation with $n$ features. An AE consists of an encoder $E_{\theta}:\mathbb{R}^{n}\to\mathbb{R}^{d}$ and a decoder $D_{\theta}:\mathbb{R}^{d}\to\mathbb{R}^{n}$. We denote the reconstruction function by
\begin{equation}
	F_{\theta}(\mathbf{z})=D_{\theta}(E_{\theta}(\mathbf{z})),
	\label{eq:ae_mapping}
\end{equation}
where $\theta$ denotes the trainable parameters. Given $N$ normal observations $\{\mathbf{z}^{(\ell)}\}_{\ell=1}^{N}$, we estimate $\theta$ by minimizing the mean squared reconstruction loss
\begin{equation}
	\mathcal{L}_{\mathrm{rec}}(\theta)
	=\frac{1}{N}\sum_{\ell=1}^{N}
	\|\mathbf{z}^{(\ell)}-F_{\theta}(\mathbf{z}^{(\ell)})\|_2^2.
	\label{eq:reconstruction_training}
\end{equation}
For a given observation, we define the reconstruction residual and the anomaly score, respectively, as
\begin{equation}
	\mathbf{r}_{\theta}(\mathbf{z})=\mathbf{z}-F_{\theta}(\mathbf{z}),
	\qquad S_{\theta}(\mathbf{z})=\|\mathbf{r}_{\theta}(\mathbf{z})\|_2^2.
	\label{eq:score_residual}
\end{equation}

The score can be decomposed into the squared residuals of the individual features,
\begin{equation}
	A_i(\mathbf{z};\theta)
	=\bigl(z_i-F_{\theta,i}(\mathbf{z})\bigr)^2,
	\qquad S_{\theta}(\mathbf{z})=\sum_{i=1}^{n}A_i(\mathbf{z};\theta).
	\label{eq:feature_attribution}
\end{equation}
Ranking features in decreasing order of $A_i$ identifies the outputs that contribute most to the anomaly score. To determine whether this procedure also identifies a perturbed input, we first examine how a perturbation propagates through the AE. We consider attributions of the total score in Section~\ref{sec:score}.

Let $\mathcal{P}$ denote the distribution of the parameters obtained by repeating the training procedure. Sources of variation include random initialization, resampling of the training data and the addition of noise during training. For a fixed observation $\mathbf{z}$, we define the parameter-induced uncertainty in the importance of feature $i$ as
\begin{equation}
	U_i(\mathbf{z})
	=\operatorname{Var}_{\theta\sim\mathcal{P}}
	[A_i(\mathbf{z};\theta)],
	\label{eq:explanation_uncertainty}
\end{equation}
assuming that the second moment exists. The distribution $\mathcal{P}$ describes variability across training runs. It may, for example, be restricted to models with comparable reconstruction losses. Parameter changes that leave $F_\theta$ unchanged make no contribution to this variance.

\subsection{Propagation of reconstruction errors}
\label{subsec:ideal_propagation}

Suppose that the normal observations lie on a smooth $m$-dimensional manifold $\mathcal{M}\subset\mathbb{R}^{n}$, where $m<n$. Let $s=n-m$. By choosing suitable coordinates, we can locally represent a point on $\mathcal{M}$ as
\begin{equation}
	\mathbf{p}(\mathbf{x})=(\mathbf{x},\mathbf{g}(\mathbf{x})),
	\qquad \mathbf{x}\in\Omega\subset\mathbb{R}^{m},
	\qquad \mathbf{g}:\Omega\to\mathbb{R}^{s}.
	\label{eq:manifold_chart}
\end{equation}
The coordinates $\mathbf{x}=(x_1,\ldots,x_m)$ parameterize the manifold locally, and the remaining coordinates are given by $\mathbf{y}=\mathbf{g}(\mathbf{x})$. The components of $\mathbf{x}$ need not be statistically independent. We assume that $\mathbf{g}$ and $F_{\theta}$ are twice continuously differentiable in the neighborhoods under consideration.

To isolate the effect of error propagation, we first assume that the AE reconstructs every point in this neighborhood on the manifold exactly, i.e.,
\begin{equation}
	F_{\theta}(\mathbf{p}(\mathbf{x}))=\mathbf{p}(\mathbf{x}),
	\qquad \mathbf{x}\in\Omega.
	\label{eq:ideal_reconstruction}
\end{equation}
This assumption is stronger than requiring zero reconstruction error on a finite training set. Let $\mathbf{x}^{*}\in\Omega$ and $\mathbf{p}^{*}=\mathbf{p}(\mathbf{x}^{*})$. For $k\le m$, differentiating $F_{\theta,k}(\mathbf{p}(\mathbf{x}))=x_k$ with respect to $x_i$ yields
\begin{equation}
	\frac{\partial F_{\theta,k}}{\partial x_i}(\mathbf{p}^{*})
	+\sum_{j=1}^{s}
	\frac{\partial F_{\theta,k}}{\partial y_j}(\mathbf{p}^{*})
	\frac{\partial g_j}{\partial x_i}(\mathbf{x}^{*})
	=\delta_{ki},
	\label{eq:tangent_coordinate_constraint}
\end{equation}
where $\delta_{ki}$ is the Kronecker delta.

For $i\ne k$, the terms on the left-hand side of Eq.~\eqref{eq:tangent_coordinate_constraint} may cancel even when the individual derivatives are nonzero. This cancellation depends on the coordinated changes in $\mathbf{x}$ and $\mathbf{g}(\mathbf{x})$ along the manifold. Collecting the constraints for all outputs gives
\begin{equation}
	T(\mathbf{x}^{*})=
	\begin{bmatrix}I_m\\J_{\mathbf{g}}(\mathbf{x}^{*})\end{bmatrix},
	\qquad
	J_{F_{\theta}}(\mathbf{p}^{*})T(\mathbf{x}^{*})
	=T(\mathbf{x}^{*}).
	\label{eq:tangent_matrix_constraint}
\end{equation}
The columns of $T$ span the tangent space of $\mathcal{M}$ at $\mathbf{p}^{*}$. Thus, exact reconstruction requires $J_{F_\theta}$ to act as the identity on this space. Equation~\eqref{eq:tangent_matrix_constraint} alone does not determine the response in directions transverse to the manifold.

To examine the effect of a small perturbation $\boldsymbol{\eta}$, we expand the residual around $\mathbf{p}^{*}$. Since $F_{\theta}(\mathbf{p}^{*})=\mathbf{p}^{*}$, we obtain
\begin{equation}
	\mathbf{r}_{\theta}(\mathbf{p}^{*}+\boldsymbol{\eta})
	=(I_n-J_{F_{\theta}}(\mathbf{p}^{*}))\boldsymbol{\eta}
	+O(\|\boldsymbol{\eta}\|_2^2).
	\label{eq:local_residual_propagation}
\end{equation}
Suppose that only feature $a$ changes, i.e., $\boldsymbol{\eta}=\varepsilon\mathbf{e}_a$. For any other feature $b\ne a$, Eq.~\eqref{eq:local_residual_propagation} gives
\begin{equation}
	r_{\theta,b}(\mathbf{p}^{*}+\varepsilon\mathbf{e}_a)
	=-\varepsilon\frac{\partial F_{\theta,b}}{\partial z_a}(\mathbf{p}^{*})
	+O(\varepsilon^2).
	\label{eq:cross_feature_propagation}
\end{equation}
Equation~\eqref{eq:cross_feature_propagation} shows that an unchanged feature can have a nonzero residual to first order in $\varepsilon$. The magnitude of this residual depends on the derivative of the corresponding output with respect to the perturbed input.

\subsection{Uncertainty in feature rankings}
\label{subsec:parameter_ambiguity}

We next consider two AEs, $F_{\theta_1}$ and $F_{\theta_2}$, that satisfy Eq.~\eqref{eq:ideal_reconstruction}. Let $J_1=J_{F_{\theta_1}}(\mathbf{p}^{*})$ and $J_2=J_{F_{\theta_2}}(\mathbf{p}^{*})$. Although $(J_1-J_2)T=0$, the two Jacobians may differ in directions transverse to $\mathcal{M}$. By Eq.~\eqref{eq:local_residual_propagation}, the difference between the residuals is
\begin{equation}
	\mathbf{r}_{\theta_1}(\mathbf{p}^{*}+\boldsymbol{\eta})
	-\mathbf{r}_{\theta_2}(\mathbf{p}^{*}+\boldsymbol{\eta})
	=-(J_1-J_2)\boldsymbol{\eta}
	+O(\|\boldsymbol{\eta}\|_2^2).
	\label{eq:residual_model_difference}
\end{equation}
Substituting the expansion of each residual into Eq.~\eqref{eq:feature_attribution} yields
\begin{equation}
	A_i(\mathbf{p}^{*}+\boldsymbol{\eta};\theta_\ell)
	=\left[\mathbf{e}_i^{\mathsf T}(I_n-J_\ell)
	\boldsymbol{\eta}\right]^2
	+O(\|\boldsymbol{\eta}\|_2^3),
	\qquad \ell\in\{1,2\}.
	\label{eq:local_attribution}
\end{equation}
The two models may therefore assign different importance scores to the same feature. The following example illustrates how this difference can reverse the ranking of two features.

\textit{Example with two features.}
Consider the two sensors described in the introduction. Their normal readings lie on the line $\mathcal{M}=\{(t,t):t\in\mathbb{R}\}$. We define a family of linear AEs with a one-dimensional latent space by
\begin{equation}
	E_a(z_1,z_2)=az_1+(1-a)z_2,
	\qquad D(h)=(h,h),\qquad 0<a<1.
	\label{eq:example_encoder_decoder}
\end{equation}
The reconstruction function and its Jacobian are given by
\begin{equation}
	F_a(\mathbf{z})=
	\begin{pmatrix}az_1+(1-a)z_2\\az_1+(1-a)z_2\end{pmatrix},
	\qquad J_{F_a}=
	\begin{pmatrix}a&1-a\\a&1-a\end{pmatrix}.
	\label{eq:example_mapping}
\end{equation}
All members of this family satisfy $F_a(t,t)=(t,t)$. They project the input onto the same line, but the direction of projection depends on $a$.

We change only the first feature of $\mathbf{p}=(t,t)$ by $\varepsilon\ne0$, obtaining $\mathbf{z}_{\varepsilon}=(t+\varepsilon,t)$. The residuals and their squared values are
\begin{equation}
	\mathbf{r}_a(\mathbf{z}_{\varepsilon})
	=\begin{pmatrix}(1-a)\varepsilon\\-a\varepsilon\end{pmatrix},
	\qquad
	\begin{aligned}
		A_1(\mathbf{z}_{\varepsilon};a)&=(1-a)^2\varepsilon^2,\\
		A_2(\mathbf{z}_{\varepsilon};a)&=a^2\varepsilon^2.
	\end{aligned}
	\label{eq:example_attributions}
\end{equation}
For $a=1/4$ and $a=3/4$, the vectors of squared residuals are
\begin{equation}
	\mathbf{A}(\mathbf{z}_{\varepsilon};1/4)
	=\frac{\varepsilon^2}{16}\begin{pmatrix}9\\1\end{pmatrix},
	\qquad
	\mathbf{A}(\mathbf{z}_{\varepsilon};3/4)
	=\frac{\varepsilon^2}{16}\begin{pmatrix}1\\9\end{pmatrix}.
	\label{eq:example_rank_reversal}
\end{equation}
The corresponding anomaly scores are equal,
\begin{equation}
	S_{1/4}(\mathbf{z}_{\varepsilon})
	=S_{3/4}(\mathbf{z}_{\varepsilon})
	=\frac{5}{8}\varepsilon^2,
	\label{eq:example_equal_score}
\end{equation}
whereas the rankings are reversed. The AE with $a=1/4$ assigns the larger squared residual to the altered feature. The AE with $a=3/4$ assigns it to the unchanged feature.

To quantify this ambiguity, suppose that each of these AEs is obtained with probability $1/2$. It follows from Eq.~\eqref{eq:explanation_uncertainty} that
\begin{equation}
	U_1(\mathbf{z}_{\varepsilon})
	=U_2(\mathbf{z}_{\varepsilon})
	=\frac{\varepsilon^4}{16}>0,
	\qquad
	\operatorname{Var}_{a\sim\mathcal{P}}
	[S_a(\mathbf{z}_{\varepsilon})]=0.
	\label{eq:example_uncertainty}
\end{equation}
Thus, the contribution of each output varies across the two AEs even though the total anomaly score is invariant. This ambiguity arises in the absence of any noise in the training data. We use equal probabilities here solely to illustrate the calculation.

In practice, an AE may reconstruct a normal observation only approximately. Let $\mathbf{b}_{\theta}=\mathbf{p}^{*}-F_{\theta}(\mathbf{p}^{*})$ denote its residual at the unperturbed observation. We then obtain
\begin{equation}
	\mathbf{r}_{\theta}(\mathbf{p}^{*}+\boldsymbol{\eta})
	=\mathbf{b}_{\theta}
	+(I_n-J_{F_{\theta}}(\mathbf{p}^{*}))\boldsymbol{\eta}
	+O(\|\boldsymbol{\eta}\|_2^2).
	\label{eq:approximate_residual}
\end{equation}
The residual now contains two contributions, the initial reconstruction error and the response to the perturbation. Similar reconstruction losses provide little information about differences between the two Jacobians. In this example, the perturbed feature is known by construction. A causal interpretation of abnormalities in observational data would require additional information.

\subsection{Shapley values and integrated gradients for the anomaly score}\label{sec:score}
The two AEs in the preceding example yield different decompositions of the same anomaly score. To compare their input attributions, let $z$ denote a standardized observation and take the training mean before screening as the reference, so that the reference vector is zero. For a subset $B$ of the feature indices $H=\{1,\ldots,n\}$, define $v(B)=S_\theta(z\odot\mathbf{1}_B)$, where $\mathbf{1}_B$ is the indicator vector of $B$. The Shapley value and the IG attribution of feature $j$ are given by
\begin{align}
 \phi_j(z)&=\sum_{B\subseteq H\setminus\{j\}}
 \frac{|B|!(n-|B|-1)!}{n!}\{v(B\cup\{j\})-v(B)\},\label{eq:shap}\\
 I_j(z)&=z_j\int_0^1\partial_j S_\theta(tz)\,dt .\label{eq:ig}
\end{align}
Both sets of signed attributions sum to $S_\theta(z)-S_\theta(0)$ when evaluated exactly. We rank the features by the absolute values of their attributions. We also consider three other ranking criteria. Gradient uses $|\partial_j S_\theta(z)|$, Replace measures the absolute change in the score when $z_j$ is replaced by $F_{\theta,j}(z)$, and Residual uses the squared residual in Eq.~\eqref{eq:feature_attribution}. The gradient of the score depends on both the residual and the reconstruction Jacobian,
\begin{equation}
 \nabla S_\theta(z)=2(I-J_{F_\theta}(z))^{\mathsf T}r_\theta(z).
\end{equation}

\begin{proposition}[Affine reconstruction]\label{prop:score}
Suppose that $F(z)=Wz+c$. Let $B=I-W$, $K=B^{\mathsf T}B$ and $b=-c$. For every feature $j$, the Shapley value in Eq.~\eqref{eq:shap} and the IG attribution in Eq.~\eqref{eq:ig} are both equal to $z_j[(Kz)_j+2(B^{\mathsf T}b)_j]$.
\end{proposition}
\noindent\emph{Proof.}
We can write the anomaly score as $S(z)=z^{\mathsf T}Kz+2b^{\mathsf T}Bz+b^{\mathsf T}b$. Substituting its gradient into Eq.~\eqref{eq:ig} and integrating along the path from $0$ to $z$ gives the stated expression for $I_j$. To compute the Shapley value, consider adding the features in a uniformly random order. Each linear term and each squared term contributes only to the feature it contains. The interaction $2K_{jk}z_jz_k$ contributes to the feature that enters later. Since either feature is equally likely to enter later, each receives half of the interaction in expectation. The constant term cancels. Summing the contributions to feature $j$ gives $\phi_j=I_j$.\hfill$\square$

\begin{figure}[pos=htbp]
  \centering
  \includegraphics[width=.97\linewidth]{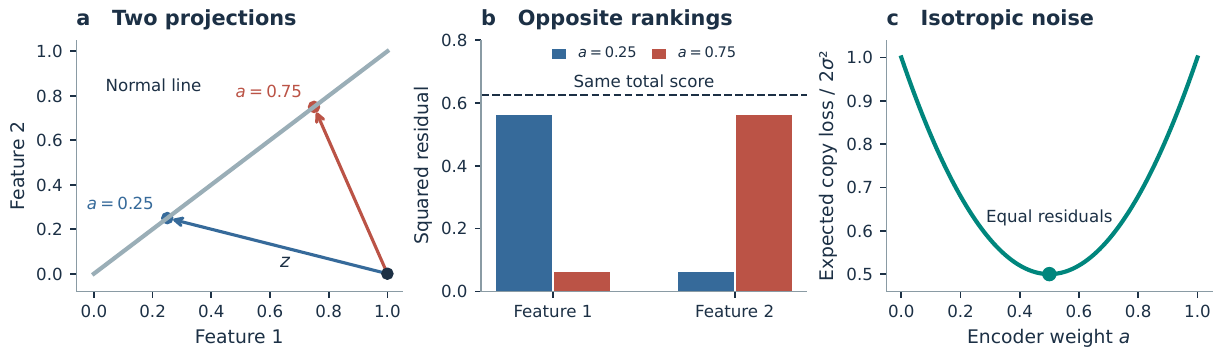}
  \caption{Anomaly explanations for two linear AEs. (a) Both AEs project $(1,0)$ onto the line of normal observations, with the projected point given by $(a,a)$. (b) The squared residuals rank the features in opposite orders although their sums are equal. (c) Under isotropic Gaussian perturbations, the expected loss is minimized at $a=1/2$, where the two residuals have equal magnitudes.}
  \label{fig:geometry}
\end{figure}

For $a=1/4$ and $a=3/4$ in Eq.~\eqref{eq:example_mapping}, the score is $S(z)=5(z_1-z_2)^2/8$ for every input. At $z=(1,0)$, both Shapley values and IG give $(5/8,0)$ for either AE. Thus, the reversal of the residual rankings in Fig.~\ref{fig:geometry} leaves the attributions of the total score unchanged. For a nonlinear AE, IG depends on the gradients along the entire integration path, and Shapley values depend on the scores of multiple masked inputs. Neither attribution can generally be inferred from the Jacobian at the observed input alone.

\section{Proposed method}
\subsection{Gaussian data augmentation}
\begin{figure}[pos=htbp]
  \centering
  \includegraphics[width=\linewidth]{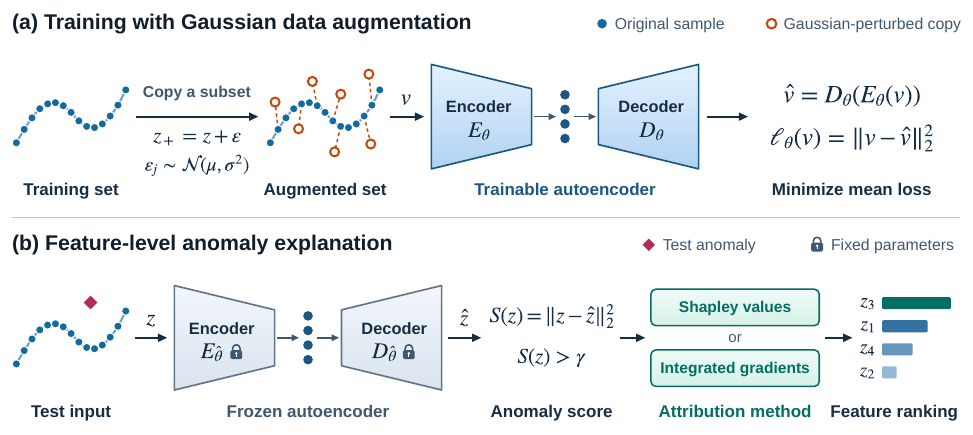}
  \caption{Gaussian data augmentation for autoencoder-based anomaly explanation.
  (a) Each dashed line connects an original observation (blue dot) to its Gaussian-perturbed copy (orange circle).
  (b) The diamond denotes a test anomaly. The bars illustrate the absolute feature attributions for this observation.}
  \label{fig:ga_ae_workflow}
\end{figure}

The preceding analysis indicates that a low reconstruction error on normal observations may leave considerable freedom in how an AE responds to perturbations. To constrain this response, we introduce Gaussian perturbations in a neighborhood of the training observations. As illustrated in Fig.~\ref{fig:ga_ae_workflow}(a), we retain all $N$ observations and randomly select $q$ of them. For each selected observation $z$, we generate one copy $z_+=z+\varepsilon$ by adding independent Gaussian noise to the eligible features. We then train the AE on the $N+q$ observations. In particular, the reconstruction target for $z_+$ is $z_+$ itself.

After training, we fix the parameters and compute the anomaly score $S(z)$ of each test observation. If $S(z)$ exceeds a threshold $\gamma$, we attribute the score to the input features as described in Section~\ref{sec:score}. In Fig.~\ref{fig:ga_ae_workflow}(b), for example, $z_3$ has the largest absolute attribution and is therefore ranked first.

\FloatBarrier

\subsection{Training data and objective function}
Let $\mathcal D_0$ denote the $N_0$ training observations after preprocessing. To reduce the influence of potential anomalies in real-world data, we first fit a preliminary AE $F_{\theta_0}$ to $\mathcal D_0$. We exclude the $\lfloor\eta N_0+0.5\rfloor$ observations with the largest reconstruction errors $\|z-F_{\theta_0}(z)\|_2^2/n$ and denote the remaining observations by $\mathcal D=\{z^{(\ell)}\}_{\ell=1}^N$. We use $\eta=0.05$ for real-world data and omit screening for the synthetic systems. Screening may also remove rare normal observations. To assess its effect, we include an AE trained on the full set $\mathcal D_0$. We use the same retained observations for all comparisons on $\mathcal D$ and initialize each AE independently of the preliminary model.

We specify the sampling fraction $f\in[0,1]$ and draw $q=\lfloor fN+0.5\rfloor$ indices uniformly without replacement. For each index $\ell$ in the resulting set $U$, we generate a perturbed copy
\begin{equation}\label{eq:newcopies}
\begin{gathered}
 z_+^{(\ell)}=z^{(\ell)}+\sigma\xi_\ell,\quad
 \xi_\ell\stackrel{\mathrm{iid}}{\sim}\mathcal N(0,C),\\
 C=\operatorname{diag}(c_1,\ldots,c_n),\quad c_k\geq 0 .
\end{gathered}
\end{equation}
For $C=I_n$, each perturbation has mean zero and variance $\sigma^2$ in every coordinate. To restrict perturbations to a subset of features, we set $c_k=1$ for each eligible feature and $c_k=0$ otherwise. In this case, only the corresponding input columns enter the Jacobian term derived below. We generate the copies once and use them throughout training. The augmented training set is
\begin{equation}\label{eq:newset}
 \mathcal D_+=\mathcal D\uplus\{z_+^{(\ell)}:\ell\in U\},\qquad |\mathcal D_+|=N+q .
\end{equation}
The multiset union $\uplus$ retains repeated observations. The perturbed copies thus constitute a fraction $q/(N+q)$ of the augmented set. Writing $r_\theta(v)=v-F_\theta(v)$, we minimize
\begin{equation}\label{eq:newloss}
 \widehat L_+(\theta)=\frac{\sum_{\ell=1}^{N}\|r_\theta(z^{(\ell)})\|_2^2+
 \sum_{\ell\in U}\|r_\theta(z_+^{(\ell)})\|_2^2}{N+q}.
\end{equation}
Setting $q=0$ in Eq.~\eqref{eq:newloss} recovers conventional AE training. For $q>0$ and $\sigma=0$, the additional observations are exact copies. Comparing this case with $\sigma>0$ at the same $q$ isolates the effect of the perturbation while keeping the sampling weights and the number of parameter updates fixed.

\subsection{Effect of Gaussian noise on the training objective}
To determine how GA affects the reconstruction function, we take the expectation of Eq.~\eqref{eq:newloss} over the Gaussian perturbations, conditional on the observations, the selected indices and $\theta$. Let $J_\ell=J_{F_\theta}(z^{(\ell)})$, $b_\ell=r_\theta(z^{(\ell)})$ and $(h_\ell)_i=\operatorname{tr}(C\nabla^2 F_{\theta,i}(z^{(\ell)}))$. The loss for the corresponding unperturbed duplicates is
\begin{equation}\label{eq:newdup}
 L_{\rm dup}(\theta;U)=\frac{N \mathcal L_{\rm rec}(\theta)+\sum_{\ell\in U}\|b_\ell\|_2^2}{N+q}.
\end{equation}
Here, $\mathcal L_{\rm rec}$ is the reconstruction loss in Eq.~\eqref{eq:reconstruction_training} evaluated on $\mathcal D$. Assume that $F_\theta$ is twice continuously differentiable in a neighborhood of each selected observation and grows at most polynomially. As $\sigma\to0$, we obtain
\begin{equation}\label{eq:newexpand}
\begin{gathered}
 \mathbb E_\xi \widehat L_+=L_{\rm dup}+
 \frac{\sigma^2}{N+q}\sum_{\ell\in U}D_\ell+o(\sigma^2),\\
 D_\ell=\|(I-J_\ell)C^{1/2}\|_F^2-b_\ell^\top h_\ell .
\end{gathered}
\end{equation}

\noindent\textit{Derivation.} Let $z=z^{(\ell)}$, $H_i=\nabla^2 F_{\theta,i}(z)$ and $v_i=\xi^\top H_i\xi$. Expanding the residual at the perturbed observation around $z$ yields
\begin{equation}\label{eq:newtaylor}
 r_\theta(z+\sigma\xi)=b_\ell+\sigma(I-J_\ell)\xi-\tfrac12\sigma^2v+R_\sigma .
\end{equation}
Within a fixed neighborhood of $z$, $R_\sigma/\sigma^2$ converges pointwise to zero and its norm is bounded by a constant multiple of $\|\xi\|^2$. Outside this neighborhood, the Gaussian tail dominates the polynomial growth of $F_\theta$. Dominated convergence then gives $\mathbb E\|R_\sigma\|^2=o(\sigma^4)$. Taking the squared norm of Eq.~\eqref{eq:newtaylor}, using $\mathbb E\xi=0$ and $\mathbb E v=h_\ell$, and summing over $\ell\in U$ yield Eq.~\eqref{eq:newexpand}. The first-order term vanishes in expectation. It may be nonzero for any particular set of perturbed observations.

To relate this expansion to error propagation, consider the effect of perturbing feature $k$. Since $C$ is diagonal, we have
\begin{equation}\label{eq:newbound}
\begin{gathered}
 c_k\sum_{i\ne k}|(J_\ell)_{ik}|^2
 \leq \|(I-J_\ell)C^{1/2}\|_F^2\\
 =\sum_{j=1}^n c_j\left[(1-(J_\ell)_{jj})^2+
 \sum_{i\ne j}|(J_\ell)_{ij}|^2\right].
\end{gathered}
\end{equation}
Under exact reconstruction, $b_\ell=0$, and the second-order term in Eq.~\eqref{eq:newexpand} depends only on the residual Jacobian. For each perturbed input, this term penalizes the response of the other outputs as well as deviations of its own derivative from one. With imperfect reconstruction, the curvature term $-b_\ell^\top h_\ell$ can have either sign. In addition, an AE with sufficient capacity may approximate the identity mapping and assign a small score to an anomalous observation. The expansion therefore does not imply that every cross-feature derivative decreases or that every anomaly becomes easier to localize.

For the linear AEs in Eq.~\eqref{eq:example_mapping}, we can evaluate the expected loss exactly. When $C=I_n$ and $q>0$, it is given by
\begin{equation}\label{eq:newexample}
 \mathbb E_\xi \widehat L_+(a)=\frac{2q\sigma^2}{N+q}\big[a^2+(1-a)^2\big].
\end{equation}
For $\sigma>0$, this expression has a unique minimum at $a=1/2$ (Fig.~\ref{fig:geometry}c). At this value, the two squared residuals in Eq.~\eqref{eq:example_attributions} are equal. Although the expected loss selects a unique projection, the residuals still provide no basis for deciding which sensor was perturbed. This example also illustrates why a reduction in variability may have little effect on localization accuracy.

\subsection{Comparison with denoising autoencoders}
In a denoising AE, the reconstruction target for $z+\sigma\xi$ is the original observation $z$. The first-order term in the residual is therefore $-\sigma J_\ell\xi$. Repeating the expansion yields the second-order coefficient $\|J_\ell C^{1/2}\|_F^2-b_\ell^\top h_\ell$. Subtracting this coefficient from $D_\ell$ in Eq.~\eqref{eq:newexpand} gives $\operatorname{tr}(C)-2\operatorname{tr}(J_\ell C)$. Thus, changing the target alters the derivative term even when the distribution of the input noise is unchanged.

The two objectives can nevertheless favor the same local reconstruction function under specific assumptions. Suppose that the AE reconstructs an $m$-dimensional manifold exactly and that the latent dimension is also $m$. At a point on the manifold, let $P$ be the orthogonal projector onto the tangent space. Since $J=J_F$ acts as the identity on this space and has rank at most $m$, its range is the tangent space. We can therefore write $J=P+B$, where $B=PB(I-P)$ maps normal vectors into the tangent space. The Frobenius inner product of $B$ and $I-P$ is zero. For isotropic noise, the two penalties satisfy
\begin{equation}\label{eq:excess}
 \|I-J\|_F^2=n-m+\|B\|_F^2,\qquad
 \|J\|_F^2=m+\|B\|_F^2.
\end{equation}
If $B=0$ is attainable, it minimizes both penalties. The resulting orthogonal projector $P$ may still have nonzero off-diagonal entries in the original feature coordinates. A perturbation in one feature can therefore affect the reconstruction of other features even at this common minimum. If either the rank assumption or the assumption of exact reconstruction is relaxed, the two objectives may favor different reconstruction functions.

\subsection{Training and anomaly explanation}
\noindent\textbf{Algorithm 1. Training an AE with Gaussian augmentation and explaining an anomaly}
\begin{enumerate}
\setlength{\itemsep}{1pt}
\item Estimate the preprocessing parameters from the full training set. For real-world data, train the preliminary AE on $\mathcal D_0$, remove the observations with the largest reconstruction errors and discard the preliminary AE.
\item Sample $U$ and generate the perturbed copies once. Add the copies to $\mathcal D$ as in Eq.~\eqref{eq:newset}.
\item Initialize a new AE. At each epoch, shuffle the $N+q$ observations. For each mini-batch $B$, update the parameters using the gradient of $|B|^{-1}\sum_{v\in B}\|v-F_\theta(v)\|_2^2$.
\item Fix the learned parameters $\hat\theta$. For a test input $z$, compute $S_{\hat\theta}(z)=\|z-F_{\hat\theta}(z)\|_2^2$. If $S_{\hat\theta}(z)$ exceeds the threshold $\gamma$, rank the features by the absolute values of their attributions.
\end{enumerate}
We evaluate feature localization on the same observations for all methods, including observations whose scores fall below the detection threshold. This allows us to assess localization separately from detection. After preprocessing and screening, the training time is $O(qn+T(N+q)C_{\rm tr})$, where $T$ is the number of epochs and $C_{\rm tr}$ is the cost of training on one observation. The perturbed copies require $O(qn)$ additional storage. At test time, Residual requires a single forward pass, IG requires repeated gradient evaluations, and the permutation estimate of the Shapley values requires several score evaluations for each ordering of the features.

\section{Experiments}\label{sec:exp}

We conducted three sets of experiments to investigate the effect of GA on anomaly explanation. First, we used synthetic data with known relationships among features to examine how a perturbation propagated through an AE. We then evaluated the agreement between feature rankings and annotations provided with seven datasets. Finally, we introduced controlled changes into recorded observations to identify the conditions under which GA improved localization.

\subsection{Experimental settings}

\paragraph{Comparison methods.}
For each random seed, we initialized three AEs with the same weights. The conventional AE used the original training observations. GA added a perturbed copy of each of $q=\lfloor fN+0.5\rfloor$ randomly selected observations. The duplication control (Dup) added exact copies of the same observations. GA and Dup used the same mini-batch order and number of updates. This comparison accounts for both the additional updates and the increased weight assigned to the selected observations. Unless otherwise specified, we used $f=0.15$ and $\sigma=0.25$ in standardized units.

\paragraph{Implementation.}
We estimated the centering and scaling parameters from the training data before screening. For the measured datasets, we excluded the 5\% of observations with the largest reconstruction errors under the preliminary AE. We then discarded this model and trained AE, Dup and GA on the basis of the same retained observations. We also trained a conventional AE on the full training set to assess the effect of screening. We used all training observations for the three synthetic systems.

All networks had layer widths $(n,h,d,h,n)$. We used the hyperbolic tangent activation function in the two layers of width $h$ and linear activations in the bottleneck and output layers. For the measured datasets, $h=\min(64,\max(12,n))$ and $d=\min(16,\lfloor n/2\rfloor)$. For training sets of fewer than 1,000 observations before augmentation, we used 100 epochs and a mini-batch size of 32. For larger sets, we used 40 epochs and a mini-batch size of 128. We initialized biases to zero and sampled weights independently from a zero-mean Gaussian distribution with variance $2/(n_{\rm in}+n_{\rm out})$. We trained the networks in double precision using Adam~\cite{adam} with $(\beta_1,\beta_2)=(0.9,0.999)$ and $\epsilon=10^{-8}$. The learning rate was 0.003 for the first 80\% of the epochs and 0.0006 thereafter. We retained the parameters from the final epoch.

\paragraph{Evaluation of feature rankings.}
We used the training mean as the reference for Shapley values and IG. For $n\leq6$, we computed the Shapley values by enumerating all subsets of features. For larger inputs, we averaged over eight randomly sampled feature orderings and their reversals, using the same orderings for all models. We approximated the IG integral using the midpoint rule with 64 intervals. We also evaluated Gradient, Replace and Residual, as defined in Section~\ref{sec:score}. We ranked features in decreasing order of absolute importance.

For a given observation, let $m$ denote the number of candidate features, $g_j$ indicate whether the feature at rank $j$ belongs to the target set, and $k=\sum_jg_j$ denote the number of targets. We computed average precision (AP) and recall at $k$ as
\begin{equation}\label{eq:ap}
 {\rm AP}=\frac{1}{k}\sum_{j=1}^{m} g_j\frac{\sum_{\ell=1}^{j}g_\ell}{j},
 \qquad {\rm Recall}@k=\frac{1}{k}\sum_{j=1}^{k}g_j .
\end{equation}
For tied scores, we evaluated precision at the end of the tied group and assigned fractional credit at the recall cutoff. Hit@1 is the proportion of cases in which the first-ranked feature belongs to the target set. With a single target and no ties, AP equals the reciprocal rank of the target. Thus, an improvement in AP can reflect a higher rank even when the target remains below first place. We refer to the arithmetic mean of the AP scores for Shapley values and IG as \emph{joint AP}. We weighted cases equally within each task and computed differences in percentage points (pp) before rounding.

\paragraph{Variability across training runs.}
To assess the reproducibility of the rankings, we calculated the proportion of pairs of training runs that ranked the same feature first for a given observation. We also calculated the sample variance of each absolute attribution across training runs and averaged the variances over observations and features. These measures quantify agreement in rank and variability in magnitude, respectively. Neither measure requires a target annotation.

The main synthetic experiments used 20 paired training runs. For the measured datasets, we used five paired seeds (0--4) for validation and ten (0--9) for testing. We obtained descriptive 95\% percentile intervals from 3,000 paired bootstrap samples. In each sample, we independently resampled training seeds and evaluation groups with replacement, using identical resampling weights for the methods compared. The intervals are conditional on the data partitions, screening results and selected hyperparameters. They do not account for task selection or multiple comparisons.

\subsection{Dependence between features and error propagation}\label{sec:synthetic}
To examine the role of feature dependence, we generated three datasets from independent Gaussian variables $u$, $v$ and $w$ with means $(1,1.5,2)$ and standard deviations $(3,5,5)$, respectively. The vertical bars in the following expressions separate independent groups of features.
\begin{align}
 {\rm Pair}   &:\quad (u,u\mid v,2v\mid w),\notag\\
 {\rm Triple} &:\quad (u,2u,3u\mid v,2v,3v)+\nu\,s\odot\xi,\label{eq:systems}\\
 {\rm Curve}  &:\quad (u,\sin u,2u\mid v,v^2\mid w).\notag
\end{align}
Here, $\xi\sim\mathcal N(0,I_6)$, $s=(3,6,9,5,10,15)$ and $\nu=0.02$. Pair contains two pairs of linearly dependent features, Triple contains two groups of three features with additive noise, and Curve includes nonlinear relationships within each of its first two groups. For each dataset, we generated 10,000 training, 1,000 calibration and 600 test observations. We set $h=16$ and used bottleneck dimensions of 3, 2 and 3, respectively. We trained the networks for 80 epochs with a mini-batch size of 256. We perturbed each feature in turn by two training standard deviations, with equal numbers of positive and negative shifts. This procedure yielded 3,000 cases for Pair and 3,600 each for Triple and Curve. We included shifts in $w$, for which the perturbed observation can remain on the manifold.

\begin{figure}[pos=htbp]
  \centering
  \includegraphics[width=.98\linewidth]{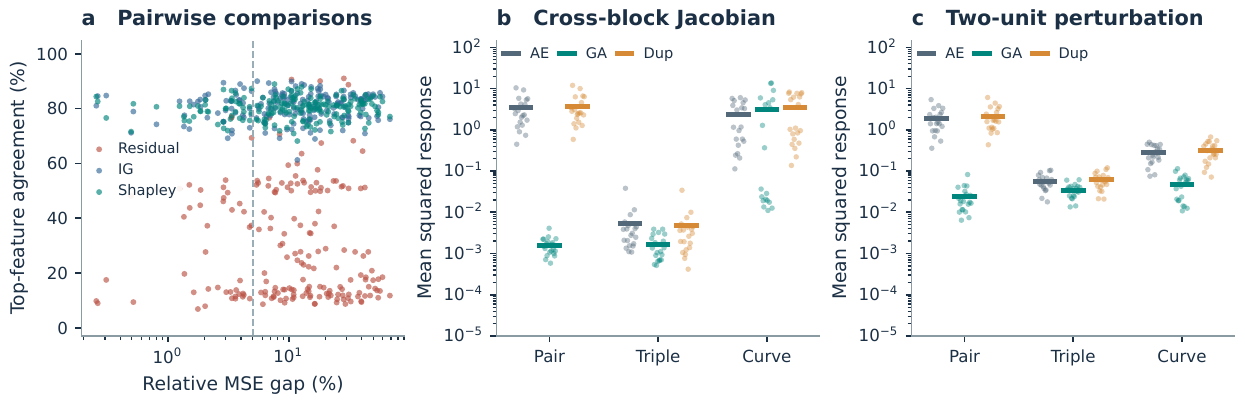}
  \caption{Reconstruction loss and propagation of perturbations across independent blocks. (a) Each point represents a pair of conventional AEs trained on Pair. The vertical line indicates a 5\% relative difference in calibration loss. (b, c) Points denote individual training runs and horizontal lines denote means over 20 runs. The response axes are logarithmic.}
  \label{fig:prop}
\end{figure}

\paragraph{Reconstruction loss and agreement between explanations.}
To investigate whether similar reconstruction losses led to similar explanations, we compared all 190 pairs of conventional AEs trained on Pair (Fig.~\ref{fig:prop}a). The two AEs with the closest calibration losses, trained with seeds 1 and 14, differed by only 0.254\% in relative mean squared error, $2|L_1-L_{14}|/(L_1+L_{14})$. Nevertheless, the same feature had the largest squared residual for both AEs in only 9.77\% of cases. For the same two AEs, first-place agreement was 84.40\% for Shapley values and 81.07\% for IG.

\paragraph{Propagation across independent blocks.}
The generating variables in one block are independent of those in the other blocks. A response outside the perturbed block therefore reflects a dependence introduced by the fitted AE. Let $B(j)$ denote the block containing input $j$. We quantified propagation across blocks by
\begin{equation}\label{eq:block}
 C_J=\frac{1}{n}\mathbb E_z\sum_{j=1}^{n}\sum_{i\notin B(j)}
 \bigl|\partial_j F_i(z)\bigr|^2 .
\end{equation}
We estimated the expectation using the 600 unperturbed test observations. To evaluate the response to a finite shift $\delta$, we replaced each derivative by $[r_i(z+\delta e_j)-r_i(z)]/\delta$, where $r(z)=z-F(z)$. For an unchanged coordinate, the residual and reconstruction responses have opposite signs and equal squared magnitudes.

As shown in Fig.~\ref{fig:prop}b,c, the effect of GA varied with the relationship among features. On Pair, $C_J$ decreased from 3.400 for AE to 0.00161 for GA, whereas the value for Dup was 3.772. On Triple, the response was small for both AE (0.00531) and GA (0.00168). On Curve, GA increased $C_J$ from 2.337 to 3.073 but reduced the response to a shift of two standard deviations from 0.279 to 0.047. Thus, for nonlinear relationships, the local derivative and the response to a finite change can vary in opposite directions.

\subsection{Localization on synthetic data}
\begin{table}[width=\linewidth,cols=6,pos=htbp]
\caption{Hit@1 (\%) for perturbations of two training standard deviations. Values are means and sample standard deviations over 20 paired runs. The last column gives the mean difference in percentage points.}\label{tab:synthetic}
\centering\small\setlength{\tabcolsep}{4pt}
\begin{tabular*}{\linewidth}{@{\extracolsep{\fill}}llrrr r@{}}\toprule
Dataset & Method & AE & Dup & GA & GA $-$ AE \\\midrule
Pair & Shapley & \sd{66.18}{2.96} & \sd{66.07}{2.62} & \sd{72.38}{1.34} & $+6.20$ \\
 & IG & \sd{65.33}{2.92} & \sd{65.18}{2.14} & \sd{72.92}{1.16} & $+7.59$ \\
 & Gradient & \sd{29.26}{8.69} & \sd{28.23}{9.57} & \sd{62.22}{3.84} & $+32.96$ \\
 & Replace & \sd{23.50}{9.45} & \sd{22.59}{10.03} & \sd{65.37}{5.97} & $+41.87$ \\
 & Residual & \sd{40.46}{13.29} & \sd{40.78}{12.77} & \sd{69.35}{5.66} & $+28.89$ \\
\midrule
Triple & Shapley & \sd{90.80}{0.35} & \sd{90.76}{0.36} & \sd{91.12}{0.18} & $+0.32$ \\
 & IG & \sd{90.78}{0.31} & \sd{90.73}{0.33} & \sd{90.98}{0.16} & $+0.20$ \\
 & Gradient & \sd{99.47}{1.66} & \sd{99.36}{1.99} & \sd{99.98}{0.07} & $+0.51$ \\
 & Replace & \sd{99.67}{0.63} & \sd{99.64}{0.68} & \sd{99.97}{0.06} & $+0.30$ \\
 & Residual & \sd{94.96}{4.46} & \sd{94.49}{5.16} & \sd{97.23}{3.34} & $+2.27$ \\
\midrule
Curve & Shapley & \sd{62.75}{5.39} & \sd{62.41}{4.94} & \sd{60.00}{5.73} & $-2.75$ \\
 & IG & \sd{63.51}{5.47} & \sd{63.72}{5.26} & \sd{60.38}{5.43} & $-3.13$ \\
 & Gradient & \sd{47.38}{5.06} & \sd{47.33}{4.26} & \sd{55.83}{5.43} & $+8.45$ \\
 & Replace & \sd{51.53}{4.21} & \sd{50.79}{3.24} & \sd{59.40}{3.57} & $+7.87$ \\
 & Residual & \sd{52.67}{3.81} & \sd{51.43}{5.30} & \sd{56.32}{5.78} & $+3.65$ \\
\bottomrule\end{tabular*}\end{table}
Table~\ref{tab:synthetic} compares the ability of the five methods to identify the perturbed feature. On Pair, GA increased Hit@1 from 66.18\% to 72.38\% for Shapley values and from 65.33\% to 72.92\% for IG. Both methods improved in all 20 paired runs. The increases were 6.20 and 7.59 pp, respectively, with 95\% intervals of [4.58, 7.83] and [6.36, 9.03] pp obtained by resampling the 20 seeds 5,000 times while holding the test cases fixed. The corresponding increases over Dup were 6.31 and 7.75 pp, indicating that duplication alone contributed little to the improvement.

We next examined whether the gain in localization accuracy could be attributed to a change in detection performance. For each model, we set the detection threshold to the 95th percentile of the scores for the unperturbed calibration observations. On Pair, the detection rate changed only slightly, from 87.04\% to 87.21\%. In comparison, the proportion of cases in which the AE detected the anomaly and Shapley values correctly identified the altered feature increased from 64.06\% to 70.29\%. Thus, most of the gain arose from improved localization.

On Triple, Hit@1 exceeded 90\% for both attribution methods under conventional training, and GA improved it by at most 0.32 pp. On Curve, first-place agreement increased from 68.73\% to 70.59\% for Shapley values and from 69.37\% to 70.03\% for IG. However, Hit@1 decreased by 2.75 and 3.13 pp, respectively. The mean variance of the absolute Shapley values also decreased, from 5.23 to 0.71. These results show that more reproducible explanations can be less accurate.

\begin{figure}[pos=htbp]
  \centering
  \includegraphics[width=.98\linewidth]{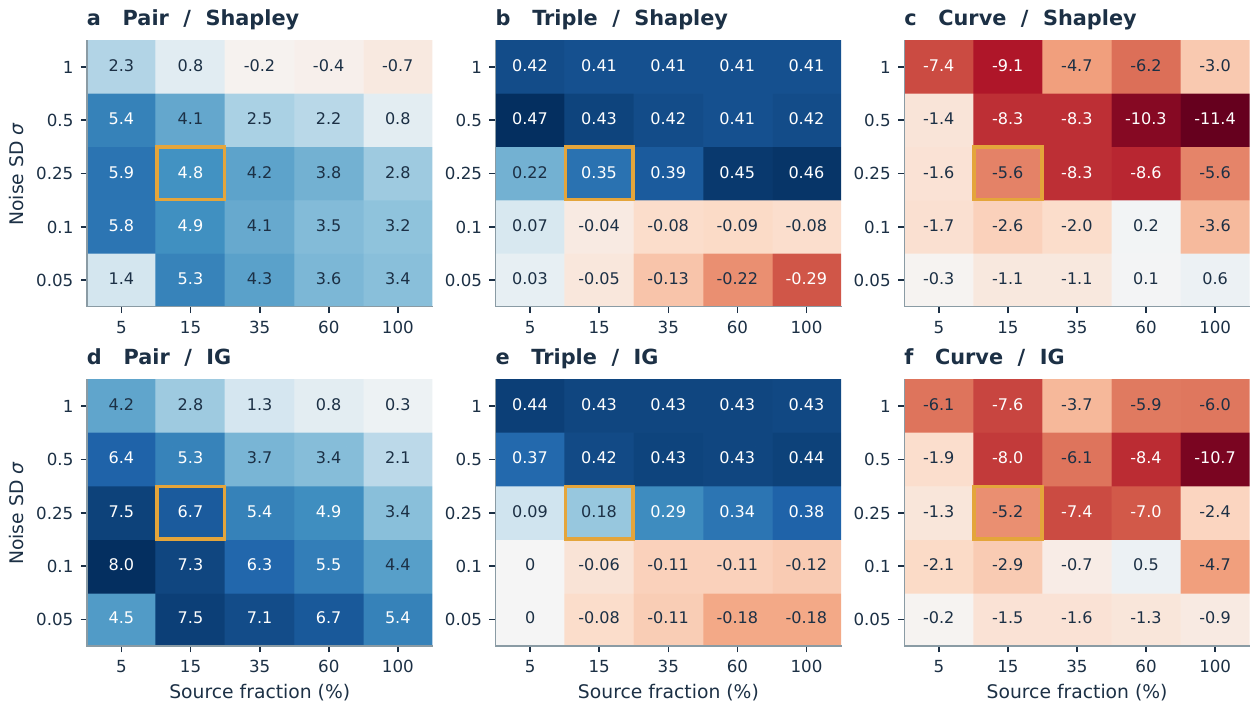}
  \caption{Change in Hit@1 from conventional training (pp). Each cell averages eight paired seeds. Blue indicates an increase and red a decrease. The outlined cell marks $f=0.15$ and $\sigma=0.25$. Each column uses a common scale for the two attribution methods.}
  \label{fig:sensitivity}
\end{figure}

\paragraph{Sensitivity analysis.}
We examined how localization varied with the sampling fraction and noise level. We evaluated each combination of $f\in\{0.05,0.15,0.35,0.60,1.00\}$ and $\sigma\in\{0.05,0.10,0.25,0.50,1.00\}$, with a corresponding Dup control at $\sigma=0$ for each $f$. For the first eight seeds, we used the same test cases, nested the sampled subsets as $f$ increased and scaled the same Gaussian draws. On Pair, GA improved Hit@1 for Shapley values in 22 of 25 settings and for IG in all 25 (Fig.~\ref{fig:sensitivity}). The three decreases for Shapley values occurred at $\sigma=1$ and $f\geq0.35$. On Curve, only three settings improved Hit@1 for Shapley values and one improved it for IG. We retained the default setting for the main synthetic comparisons. Supplementary Figs.~\suppfigref{1}--\suppfigref{6} present the corresponding controls and sensitivity analyses.

\FloatBarrier

\subsection{Feature localization on annotated datasets}\label{sec:real}

\paragraph{Selection of the augmentation parameters.}
We next investigated whether GA improved localization when the target features were identified by the original annotations. The seven datasets included images with annotated defects, measurements associated with abnormal events and records with corrected fields. We selected a common pair of parameters for all five explanation methods on each dataset $D$. Let $A_{Dsr}(f,\sigma)$ denote the validation AP averaged over cases for training seed $s$ and explanation method $r$. We maximized joint validation AP by selecting
\begin{equation}\label{eq:choice}
 (f_D,\sigma_D)=\mathop{\rm arg\,max}_{(f,\sigma)\in\mathcal G}
 \frac{1}{10}\sum_{s=0}^{4}\ \sum_{r\in\{\mathrm{Shapley},\mathrm{IG}\}} A_{Dsr}(f,\sigma),
\end{equation}
where $\mathcal G$ consists of the 25 combinations with positive noise levels in Fig.~\ref{fig:sensitivity}. The conventional AE and the five Dup settings served as controls. Restricting the search to positive noise levels allowed us to quantify the effect of augmentation even when all 25 settings performed worse than AE. We ranked the datasets by the improvement in validation AP over AE and examined the first three in greater detail. Neither the choice of parameters nor this ranking used test AP. As the same test partitions had previously been examined at the default setting, we regard the comparisons as exploratory.

\paragraph{Image defects and storage system anomalies.}
For the bottle category of MVTec AD~\cite{mvtec}, we converted each image to grayscale, resized it to $64\times64$ pixels and divided it into nonoverlapping $8\times8$ patches. We reserved 12 normal images for calibration and sampled 4,096 patches for training, of which 3,891 remained after screening. We centered the intensities at each position within a patch and scaled them by a pooled standard deviation. A pixel in the resized defect mask was labeled positive if the average over its source region was positive. We assigned every third defective image in filename order to validation and the remaining images to testing. We combined the patchwise attributions to rank all 4,096 pixels in each image.

The SHAD dataset~\cite{shad} comprises 215 time series, each with 171 storage system measurements. For training, we sampled 48 observations from each of 70 normal series. We reserved 13 additional normal series for calibration. Of the 132 anomalous series, we assigned every third series in identifier order to validation. Within each series, we averaged the absolute attributions at four equally spaced annotated time points and compared the resulting ranking with the union of the annotated features.

\paragraph{Server anomalies and other annotated datasets.}
For the Server Machine Dataset (SMD)~\cite{smd}, we trained a separate AE for each of 28 machines, using 2,048 training and 500 calibration observations from successive periods. Of 327 annotated intervals, 322 matched the event boundaries and were retained. We evaluated the rankings of 38 features using four equally spaced observations per event. We used events from group 1 for validation and events from the 20 machines in groups 2 and 3 for testing.

The other four datasets comprised corrected water measurements from Logan River~\cite{logan}, images of defective candles from VisA~\cite{visa}, annotated electroencephalographic (EEG) channels from PhysioMotion~\cite{motion} and corrected time fields from Flights~\cite{raha}. We partitioned the Logan River data by year, using 2020--2022 for fitting and calibration, 2023 for validation and 2024 for testing. We partitioned VisA by image, PhysioMotion by participant and Flights by flight identifier. Each case contained at least one target and one non-target. According to the dataset, the units for resampling were images, storage series, machines, site-days, participants or flights.

\begin{table}[width=\linewidth,cols=9,pos=htbp]
\caption{Joint AP (\%) on the seven annotated test sets, ordered by the gain in validation AP ($\Delta V$, pp). $V/T$ gives the numbers of validation and test cases. Fixed and Tuned refer to GA with the default and validation-selected parameters, respectively. Dup uses the sampling fraction selected for tuned GA. Brackets indicate paired 95\% intervals in pp.}\label{tab:annotated}
\centering\footnotesize\setlength{\tabcolsep}{2pt}
\begin{tabular*}{\linewidth}{@{\extracolsep{\fill}}lrrrrrrrr@{}}\toprule
Dataset & $V/T$ & $f_D,\sigma_D$ & $\Delta V$ & AE & Fixed & Dup & Tuned & Tuned $-$ AE\\\midrule
MVTec (bottle) & 21/42 & 1.00, 0.50 & $+3.37$ & 7.69 & 7.60 & 7.70 & 9.96 & $+2.27\;[1.28, 3.31]$ \\
SHAD & 44/88 & 0.60, 1.00 & $+1.47$ & 31.73 & 32.40 & 31.67 & 32.91 & $+1.18\;[0.86, 1.52]$ \\
SMD & 109/213 & 1.00, 0.50 & $+0.92$ & 71.80 & 71.63 & 71.64 & 71.28 & $-0.52\;[-1.69, 0.47]$ \\
Logan River & 5,000/5,000 & 0.60, 0.50 & $+0.48$ & 74.46 & 74.63 & 74.70 & 74.77 & $+0.31\;[-0.07, 0.72]$ \\
VisA (candle) & 20/40 & 0.05, 1.00 & $+0.31$ & 0.87 & 0.93 & 0.86 & 0.86 & $-0.01\;[-0.18, 0.15]$ \\
PhysioMotion & 317/314 & 0.15, 0.05 & $-0.34$ & 49.77 & 47.93 & 49.88 & 49.14 & $-0.63\;[-1.08, -0.21]$ \\
Flights & 103/74 & 0.05, 0.05 & $-1.08$ & 72.22 & 71.35 & 73.01 & 73.35 & $+1.13\;[-0.95, 3.71]$ \\
\bottomrule\end{tabular*}\end{table}

\paragraph{Localization performance on the test sets.}
With the parameters selected on the validation sets, GA increased joint test AP on four of the seven datasets (Table~\ref{tab:annotated}). For MVTec AD and SHAD, the lower bounds of the 95\% intervals exceeded zero in comparisons with both AE and Dup. GA outperformed AE in all ten paired runs on each dataset. After averaging over seeds, we observed an increase in 33 of 42 bottle images and 79 of 88 storage series. To examine the sensitivity of parameter selection, we omitted one validation group at a time. The selected setting remained unchanged for all 21 omissions on MVTec AD and for 32 of 44 on SHAD. The mean increases on the omitted groups were 3.37 and 1.23 pp, respectively.

\begin{figure}[pos=htbp]
  \centering
  \includegraphics[width=.98\linewidth]{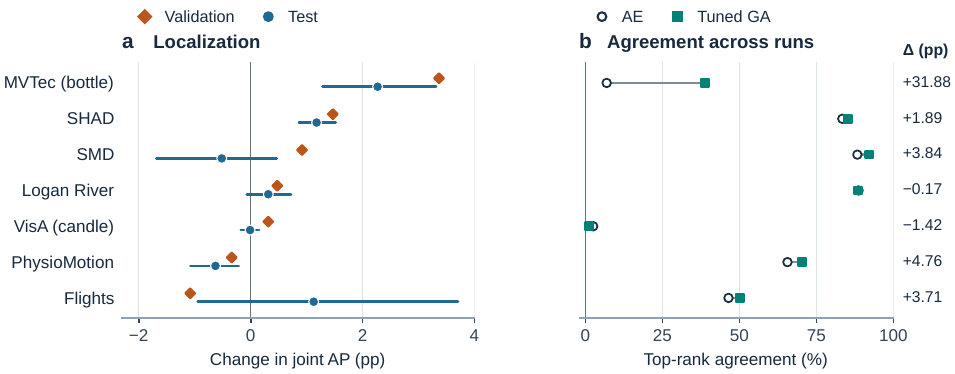}
  \caption{Localization and reproducibility on annotated data. (a) Change in joint AP with tuned GA relative to AE. The lines show paired 95\% intervals for the test comparisons. (b) Probability that two runs ranked the same feature first, averaged over Shapley values and IG. Numbers at the right give the change in agreement.}
  \label{fig:transfer}
\end{figure}

The number of annotated features varied considerably across observations. To interpret the absolute AP values, we calculated the expected AP of a uniformly random ranking for each annotation mask. For $k$ targets among $m$ features, this expectation is
\begin{equation}\label{eq:random}
 \frac{H_m}{m}+\left(1-\frac{H_m}{m}\right)\frac{k-1}{m-1},
 \qquad H_m=\sum_{j=1}^{m}\frac{1}{j}.
\end{equation}
Conditioning on a target at rank $j$, the expected number of targets preceding it is $(j-1)(k-1)/(m-1)$. Substitution into the definition of AP gives Eq.~\eqref{eq:random}. We averaged this expectation over the test observations. On MVTec AD, joint AP increased from 7.69\% with AE to 9.96\% with tuned GA, exceeding the random reference of 8.79\%. GA at the default setting achieved 7.60\%. On SHAD, joint AP increased from 31.73\% to 32.91\%, but both values remained below the random reference of 33.63\%. Thus, the improvement over the two trained controls on SHAD was reproducible, although the absolute localization accuracy remained low.

On SMD, the 0.92 pp increase in validation AP was followed by a 0.52 pp decrease on the test machines. Screening alone increased Shapley AP from 68.60\% to 71.70\%. Adding Gaussian noise subsequently reduced it to 71.35\%. On Flights, joint AP decreased on the validation set and increased by 1.13 pp on the test set, with a 95\% interval that included zero. Giving each of the seven datasets equal weight, the mean increase in joint test AP was 0.53 pp over AE and 0.40 pp over Dup (Fig.~\ref{fig:transfer} and Supplementary Tables~\supptabref{1} and \supptabref{2}).

\subsection{Localization of single-feature perturbations}\label{sec:edits}
Several features may be annotated during an abnormal event, even if the initial change occurs in a single feature. To evaluate localization when the altered feature was known, we shifted one feature of a held-out observation by $+2$ or $-2$ training standard deviations. For each feature, we generated four validation and eight test cases with equal numbers of positive and negative shifts. The validation and test observations were disjoint. Within a partition, several perturbations could originate from the same observation. We therefore resampled each original observation together with all its perturbed versions. We selected the augmentation parameters using Eq.~\eqref{eq:choice}, independently of the results for sample-level detection (Supplementary Tables~\supptabref{3} and \supptabref{4}).

\begin{table}[width=\linewidth,cols=9,pos=htbp]
\caption{Localization of single-feature perturbations. $n$ is the input dimension and $T/B$ gives the numbers of test cases and distinct original observations. AE, Dup and tuned GA are compared using joint AP (\%). The last two columns give paired differences in pp. The 95\% intervals for GA versus AE account for training seeds and repeated use of original observations.}\label{tab:edits}
\centering\footnotesize\setlength{\tabcolsep}{2pt}
\begin{tabular*}{\linewidth}{@{\extracolsep{\fill}}lrrrrrrrr@{}}\toprule
Dataset & $n$ & $T/B$ & $f_D,\sigma_D$ & AE & Dup & GA & GA $-$ AE & vs.\ Dup\\\midrule
Exathlon & 32 & 256/194 & 0.60, 0.50 & 28.51 & 28.38 & 36.82 & $+8.32\;[3.38, 13.02]$ & $+8.44$ \\
KDD Cup 1999 & 34 & 272/269 & 0.60, 1.00 & 65.93 & 65.54 & 72.11 & $+6.18\;[3.18, 9.51]$ & $+6.58$ \\
Hydraulics (means) & 17 & 136/60 & 0.35, 0.25 & 52.50 & 52.63 & 54.66 & $+2.16\;[0.22, 4.04]$ & $+2.03$ \\
IMPC & 9 & 72/54 & 0.05, 0.25 & 80.56 & 80.62 & 80.58 & $+0.01\;[-0.23, 0.28]$ & $-0.05$ \\
Credit card & 29 & 232/232 & 1.00, 0.10 & 61.87 & 60.89 & 60.75 & $-1.12\;[-5.72, 3.28]$ & $-0.13$ \\
\bottomrule\end{tabular*}\end{table}

The largest increases in joint AP occurred on the App1 subset of Exathlon~\cite{exathlon} and the simulated network traffic in KDD Cup 1999~\cite{kdd99} (Table~\ref{tab:edits}). On Exathlon, joint AP increased by 8.32 pp, whereas Hit@1 decreased from 4.06\% to 3.16\%. The gain in AP therefore arose from improvements below the first position. On KDD Cup 1999, both measures improved, with Hit@1 increasing from 53.11\% to 60.55\%. The Exathlon results are limited to two traces from one application, and resampling individual observations does not account for temporal dependence.

On the hydraulic dataset~\cite{hydraulic}, perturbing one of 17 cycle means yielded a 2.16 pp increase in joint AP. We return to these recordings in Section~\ref{sec:signals} using a different representation, partition and target. The two experiments share a data source. On the International Mouse Phenotyping Consortium (IMPC) data, joint AP changed by only 0.01 pp, and on the credit card data it decreased by 1.12 pp. The targets in these experiments identify the imposed perturbations and provide no evidence about the causes of naturally occurring events.
\FloatBarrier

\subsection{Controlled perturbations of recorded signals}\label{sec:signals}
In practice, an anomaly may affect a group of related measurements or develop gradually during a recording. To investigate how the pattern of change affected localization, we first evaluated GA at the default setting on 22 additional tasks comprising simulated systems, controlled perturbations of measured data and datasets with source annotations. Joint AP improved over AE on 13 tasks and over both controls on 12 (Supplementary Table~\supptabref{7}). We selected the four tasks with the largest observed increases over AE for further analysis. All four involved controlled perturbations of real measurements. Because we selected these tasks after examining the results, the gains characterize these particular experiments and should not be interpreted as estimates of performance on new datasets.

\begin{table}[width=\linewidth,cols=8,pos=htbp]
\caption{Data partitions and network dimensions for the four selected tasks. Train gives the numbers of observations before and after screening. Cal., Val. and Test denote calibration observations, perturbed validation cases and perturbed test cases, respectively. Groups are the resampling units. The three hidden layers have widths $h,d,h$.}\label{tab:design}
\centering\small\setlength{\tabcolsep}{2.5pt}
\begin{tabular*}{\linewidth}{@{\extracolsep{\fill}}lrrrrrrl@{}}\toprule
Task & $n$ & $h,d$ & Train & Cal. & Val. & Test & Groups\\\midrule
Hydraulics & 28 & 28, 14 & $879\to835$ & 150 & 240 & 600 & 30 operating blocks\\
Speech & 16 & 16, 8 & $3{,}670\to3{,}486$ & 500 & 288 & 1,536 & 8 participants\\
CTG & 21 & 21, 10 & $951\to903$ & 164 & 284 & 628 & 48 source files\\
Smart Factory & 18 & 18, 9 & $2{,}048\to1{,}946$ & 500 & 200 & 600 & 22 runs\\
\bottomrule\end{tabular*}\end{table}

\paragraph{Hydraulic systems.}
We divided 1,449 stable cycles into 144 contiguous blocks within which the operating conditions remained constant and assigned each block to a single partition (Table~\ref{tab:design}). Stable cycles could differ in component state. For each 60-s cycle, we calculated the mean and standard deviation of the signal from each of 14 physical sensors. We selected one sensor per test cycle and perturbed its signal in two ways. We either added a constant offset of $\pm2s$ or introduced a linear drift from zero to $\pm4s$ with the same sign, where $s$ denotes the training standard deviation of the cycle means for that sensor. Both perturbations changed the mean by the same amount, whereas the drift could also alter the within-cycle standard deviation. We summed the absolute attributions of the two summary measures for each sensor and ranked the 14 sensors.

\paragraph{Speech recordings from participants with Parkinson's disease.}
The Parkinsons Telemonitoring dataset comprises 5,875 recordings from 42 participants~\cite{speech,tsanas}. We used 16 voice measures and assigned 26, 4, 4 and 8 participants to training, calibration, validation and testing, respectively. For each participant, we paired consecutive recordings and exchanged either a single measure or a group of five jitter or six shimmer measures between recordings. We used the same pairs for both types of exchange. Each test participant contributed 96 recordings per condition. We excluded diagnosis and clinical scores from the feature rankings.

\paragraph{Cardiotocography (CTG).}
We retained 1,647 distinct records classified as normal, each with 21 features, from 275 source files~\cite{ctg}. We partitioned the data by source file and paired records within each file. For each pair, we exchanged either a single variability measure or four summaries of the heart rate histogram (mode, mean, median and variance). We labeled only the entries whose values changed. Excluding 36 unchanged test cases left 298 cases with changes in variability and 330 with changes in histogram summaries from 48 files. Distinct files may contain records from the same patient. During training, we applied Gaussian noise to seven continuous features with nonzero variance using the diagonal mask in Eq.~\eqref{eq:newcopies}. The remaining features were left unchanged.

\paragraph{Smart Factory.}
We selected 18 sensor variables from the high storage system (HRSS) dataset~\cite{factory}. We divided 106 equipment runs in chronological order into 63 training, 11 calibration, 10 validation and 22 test runs and sampled observations labeled as normal. In 300 test cases we altered a single variable. In another 300 cases we altered the position, power and voltage of the same module. We added independent zero-mean Gaussian perturbations with a standard deviation equal to three times the training standard deviation of each affected variable. The target mask identified the variables altered in this experiment.

\subsection{Effect of the perturbation pattern on feature localization}\label{sec:effects}

\begin{table}[width=\linewidth,cols=7,pos=htbp]
\caption{Joint test AP (\%) for controlled changes in recorded signals. Values are means over ten paired runs. Dup uses the same source rows as GA within each panel. Differences are in pp with paired 95\% intervals. The four tasks were selected using the fixed-setting comparison with AE.}\label{tab:semi}
\centering\footnotesize\setlength{\tabcolsep}{2pt}
\begin{tabular*}{\linewidth}{@{\extracolsep{\fill}}lrrrrrr@{}}\toprule
Task & $f,\sigma$ & AE & Dup & GA & GA $-$ AE & GA $-$ Dup\\\midrule
\multicolumn{7}{@{}l}{\textit{A. Fixed augmentation}}\\[2pt]
Hydraulics & 0.15, 0.25 & 90.45 & 89.99 & 94.56 & $+4.11\;[2.37, 6.21]$ & $+4.57\;[2.71, 6.70]$ \\
Speech & 0.15, 0.25 & 51.98 & 51.80 & 54.40 & $+2.42\;[1.43, 3.50]$ & $+2.60\;[1.61, 3.69]$ \\
CTG & 0.15, 0.25 & 24.79 & 24.33 & 27.19 & $+2.40\;[0.90, 3.97]$ & $+2.86\;[1.95, 3.92]$ \\
Smart Factory & 0.15, 0.25 & 72.49 & 72.27 & 74.12 & $+1.63\;[0.90, 2.43]$ & $+1.84\;[1.32, 2.43]$ \\
\midrule
\multicolumn{7}{@{}l}{\textit{B. Validation-selected augmentation}}\\[2pt]
Hydraulics & 0.60, 0.25 & 90.45 & 89.70 & 95.73 & $+5.28\;[2.90, 8.09]$ & $+6.03\;[3.63, 8.73]$ \\
Speech & 1.00, 0.25 & 51.98 & 53.00 & 55.72 & $+3.74\;[2.27, 5.19]$ & $+2.71\;[1.41, 4.04]$ \\
CTG & 1.00, 0.25 & 24.79 & 25.93 & 28.48 & $+3.69\;[1.90, 5.51]$ & $+2.55\;[1.36, 3.95]$ \\
Smart Factory & 1.00, 1.00 & 72.49 & 70.60 & 77.51 & $+5.02\;[3.67, 6.56]$ & $+6.91\;[5.20, 8.82]$ \\
\bottomrule\end{tabular*}\end{table}

At the default setting, GA increased joint AP by 4.11 pp on the hydraulic data, 2.42 pp on speech recordings, 2.40 pp on CTG and 1.63 pp on Smart Factory (Table~\ref{tab:semi}A). The increases over Dup ranged from 1.84 to 4.57 pp. Both Shapley values and IG improved on each task. The largest improvement in Hit@1 occurred on the hydraulic data, for which the proportion of cases in which the altered sensor ranked first increased from 87.03\% to 92.54\%.

\paragraph{Comparison of perturbations within each dataset.}
The hydraulic experiment allowed us to compare two perturbations that produced the same change in the mean signal. GA increased joint AP over AE by 5.27 pp for a constant offset and by 2.94 pp for a linear drift. The paired difference over the same 300 cycles was 2.33 pp [0.54, 4.24]. On the speech data, GA outperformed AE by 4.98 pp when a single voice measure was exchanged, whereas the difference for an entire group of measures was $-0.14$ pp [$-1.43$, 0.94]. The contrast between the two effects was 5.13 pp [2.39, 8.13] and was positive for all eight participants. We resampled both versions of each observation together.

\begin{figure}[pos=htbp]
  \centering
  \includegraphics[width=.99\linewidth]{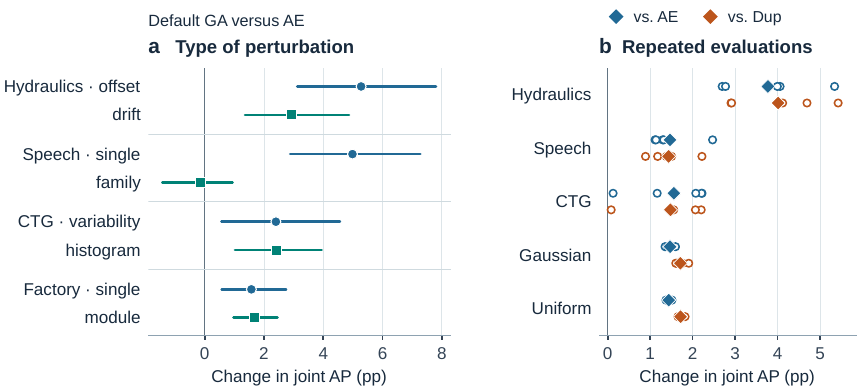}
  \caption{Effect of the perturbation and the split at the fixed setting. (a) Mean gain over AE and paired 95\% intervals for each condition. (b) Open circles denote five repetitions per comparison and diamonds their means. The last two rows use new Gaussian and uniform changes on the same Smart Factory records. Points can overlap.}
  \label{fig:within}
\end{figure}

For CTG, the increases in joint AP were similar for a change in a variability measure (2.40 pp) and changes in the histogram summaries (2.41 pp). On Smart Factory, the corresponding increases were 1.57 pp for a single variable and 1.69 pp for the three variables of one module (Fig.~\ref{fig:within}a). The difference observed in the speech data therefore depended on the measures exchanged. The number of altered features alone could not account for the results across datasets.

\paragraph{Repeated evaluations.}
We repeated the comparison at the default setting using five partitions of the hydraulic blocks, five participant folds for speech and five file folds for CTG. The respective mean increases over AE were 3.77, 1.47 and 1.56 pp (Fig.~\ref{fig:within}b). Some hydraulic test blocks occurred in more than one partition. In all five speech folds, GA improved localization when one measure was exchanged and reduced accuracy when the entire group was exchanged. The mean changes were $+4.43$ and $-1.50$ pp, respectively. For Smart Factory, we held the fitted networks and test observations fixed and generated five new sets of perturbations for each of two distributions. The mean gains were 1.47 pp for Gaussian noise and 1.44 pp for uniform noise with the same variance. GA achieved higher overall joint AP than both controls in all 25 comparisons (Supplementary Table~\supptabref{10}).

\paragraph{Effect of parameter selection.}
We applied the same 25-setting validation procedure to the four selected tasks (Table~\ref{tab:semi}B). With the selected parameters, GA improved joint AP over AE by 5.28 pp for the hydraulic data, 3.74 pp for speech, 3.69 pp for CTG and 5.02 pp for Smart Factory. Parameter selection was most sensitive to the composition of the speech validation set. Omitting any one of the four validation participants changed the selected setting, and the mean change on the omitted participants was $-0.09$ pp. For CTG, omitting any one of the 23 validation files with usable pairs left the selected setting unchanged (Supplementary Table~\supptabref{9}).

\subsection{Error propagation, reproducibility and localization accuracy}\label{sec:mechanism}

To relate the experimental results to the analysis in Section~\ref{sec:theoretical_analysis}, we measured the off-diagonal entries of the reconstruction Jacobian on a set $\mathcal C$ of up to 64 equally spaced calibration observations. For each of the four signal tasks, we also compared a perturbed observation $z+\delta$ with its original value $z$. Let $G$ denote the affected coordinates, including both summary measures of the selected sensor in the hydraulic experiment. We defined
\begin{equation}\label{eq:off}
 Q=\frac{1}{n|\mathcal C|}\sum_{z\in\mathcal C}\sum_{i\ne j}|\partial_j F_i(z)|^2,
 \qquad P=\mathbb E_{z,\delta}
 \frac{\sum_{i\notin G}|F_i(z+\delta)-F_i(z)|^2}{\|\delta\|_2^2}.
\end{equation}
The quantity $Q$ includes every pair of distinct input and output coordinates, whereas $C_J$ includes only pairs from different blocks. The quantity $P$ measures the normalized change in the reconstruction of unaffected features after a finite perturbation. For these features, the squared change in the reconstruction equals that in the residual.

\begin{table}[width=\linewidth,cols=6,pos=htbp]
\caption{Error propagation and feature rankings for conventional training and default GA. Each arrow connects the value for AE to that for GA. Agreement is the proportion of run pairs with the same first-ranked feature. Agreement, Hit@1 and Recall@$k$ are percentages averaged over Shapley values and IG.}\label{tab:strength}
\centering\footnotesize\setlength{\tabcolsep}{2pt}
\begin{tabular*}{\linewidth}{@{\extracolsep{\fill}}lrrrrr@{}}\toprule
Task & $Q$ & $P$ & Agreement & Hit@1 & Recall@$k$\\\midrule
Hydraulics & $0.697\to 0.143$ & $0.594\to 0.146$ & $86.46\to 93.10$ & $87.03\to 92.54$ & $87.03\to 92.54$ \\
Speech & $0.629\to 0.157$ & $0.529\to 0.122$ & $42.51\to 56.91$ & $41.38\to 43.75$ & $38.15\to 41.61$ \\
CTG & $1.390\to 0.995$ & $0.237\to 0.240$ & $46.28\to 50.35$ & $12.89\to 15.44$ & $12.25\to 14.75$ \\
Smart Factory & $0.489\to 0.342$ & $0.352\to 0.265$ & $73.97\to 76.90$ & $77.15\to 78.11$ & $63.57\to 65.37$ \\
\bottomrule\end{tabular*}\end{table}

At the default setting, GA reduced $Q$ and increased first-place agreement on all four tasks (Table~\ref{tab:strength}). On the speech data, $P$ decreased from 0.529 to 0.122. On CTG, $P$ changed little, from 0.237 to 0.240, although $Q$ decreased and AP increased. On the hydraulic data, the mean variance of the absolute Shapley values increased by 36.4\%, while first-place agreement increased by 6.64 pp. Thus, variation in the magnitude of an attribution need not change the position of the corresponding feature in the ranking.

The results for the annotated server events further illustrate the distinction between agreement and accuracy. On SMD, tuned GA reduced $Q$ from 1.062 to 0.127, a decrease of 88\%. First-place agreement increased from 88.26\% to 92.11\%, whereas the proportion of cases in which the top-ranked feature belonged to the annotated set decreased from 73.50\% to 71.83\%. Joint AP improved on only six of the 20 test machines. On MVTec AD and SHAD, $Q$ decreased from 0.257 to 0.205 and from 0.396 to 0.105, respectively, and joint AP increased on both datasets (Supplementary Table~\supptabref{5}).

\begin{figure}[pos=htbp]
  \centering
  \includegraphics[width=.99\linewidth]{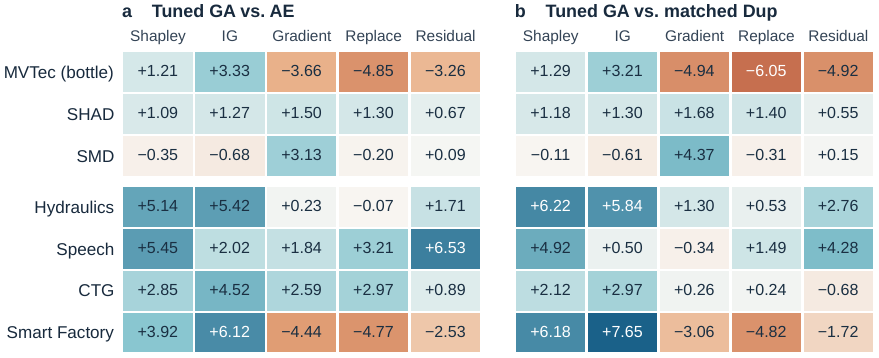}
  \caption{Changes in test AP (pp) for individual explanation methods. Each row uses one validation-selected GA setting. Columns report changes relative to (a) AE and (b) matched Dup. The upper rows use source annotations. The lower rows use controlled changes to recorded signals. Blue marks gains and orange marks losses.}
  \label{fig:methods}
\end{figure}

\paragraph{Dependence on the explanation method.}
The benefit of GA varied among the five explanation methods (Fig.~\ref{fig:methods} and Supplementary Table~\supptabref{8}). For bottle images, AP increased from 8.91\% to 10.13\% for Shapley values and from 6.47\% to 9.79\% for IG. For Replace, AP decreased from 19.95\% to 15.10\% but remained higher than that of either method with tuned GA. On Smart Factory, AP increased by 6.12 pp for IG and decreased by 4.77 pp for Replace. On SHAD, all five methods improved over AE. To assess numerical sensitivity, we repeated the attribution calculations for the first three pairs of models on MVTec AD, SHAD and SMD. Increasing the number of feature orderings to 64 for Shapley values and the number of integration points to 256 for IG changed mean AP by at most 0.17 pp and less than 0.001 pp, respectively (Supplementary Table~\supptabref{6}).
\FloatBarrier

\section{Discussion}\label{sec:discussion}
\subsection{Effect of Gaussian augmentation on the reconstruction function}
The interdependence among features has two consequences for AE-based anomaly explanation. It enables the AE to detect an observation that departs from the relationships learned during training. It also allows a perturbation in one feature to affect the reconstruction of other features. Our results on Pair illustrate how these effects can be separated. The proportion of detected anomalies changed by less than 0.2 pp, whereas the proportion for which the altered feature ranked first increased by more than 6 pp for both Shapley values and IG.

The comparison with Dup helps explain this improvement. Duplicating a training observation increases its weight in the loss and the number of parameter updates, while leaving the set of distinct input values unchanged. Perturbing the same observation also constrains the reconstruction function in its neighborhood. The increases over Dup on Pair, MVTec AD and the four selected signal tasks indicate that the perturbations contributed to the observed gains. Screening had a separate effect. On SMD, for example, screening improved localization with Shapley values, whereas the subsequent addition of noise reduced accuracy.

The expansion in Eq.~\eqref{eq:newexpand} describes the local behavior of the reconstruction residual. Shapley values and IG can also depend on the behavior of the AE farther from the training observations, since masking a feature or moving along an integration path may disrupt the relationships among features. This distinction helps explain why a reduction in the off-diagonal response alone provides limited information about localization accuracy.

The interpretation of a ranking also depends on the annotations. A variable can respond to an event without being annotated. In SHAD, for example, \texttt{objects\_missing\_count} was constant during training and was never annotated. Nevertheless, both Shapley values and IG ranked it first in 25 of 88 test series in every run of AE and tuned GA. Replacing this variable with its training mean in the first three paired runs changed mean AP by at most 0.04 pp. The low AP on SHAD therefore cannot be attributed to this variable alone.

The speech data provide a further example of the role of feature dependence. Exchanging a single jitter or shimmer measure between recordings may disrupt its relationship with the remaining measures. Exchanging the entire group can preserve the relationships within the group. This interpretation is consistent with the opposite effects of GA observed across the five participant folds. However, the two exchanges also differ in the number and magnitude of the changes. Varying these factors independently would help determine their respective contributions.

\subsection{Scope and limitations}
Training with fixed augmentation parameters requires no feature annotations. Selecting the parameters by maximizing joint AP requires labeled validation data and favors the two attribution methods included in this objective. In the speech experiment, omitting a single validation participant changed the selected parameters. When few labeled observations are available, it would be useful to include conventional training ($f=0$) among the candidates and to evaluate the selection procedure in an independent cohort.

We selected the four signal tasks after comparing the effects of the default setting across 22 tasks. The reported intervals do not account for this selection. Repeated partitions assess sensitivity to the choice of observations within a dataset, and independent data are needed to establish generalizability. Moreover, the target masks identify the measurements that we altered. They do not establish the physiological cause of an abnormality or the component responsible for a fault. The small number of participants, temporal dependence and possible overlap of patients across CTG files further limit the interpretation of these results. Evaluation at additional sites with independently annotated events would help establish whether the observed gains extend to naturally occurring anomalies.

\section{Conclusion}
We investigated how uncertainty in the reconstruction function affects the explanation of anomalies by AEs. Even when two AEs reconstruct the normal data exactly, a change in one feature can produce different patterns of reconstruction errors in the other features. We introduced Gaussian perturbations during training to constrain this response. The resulting improvement in localization was most evident for redundant feature pairs and depended on the relationships disrupted by the perturbation. In particular, the same augmentation procedure improved localization of an individual voice measure but reduced accuracy when a group of related measures was exchanged. These findings indicate that the reproducibility of a feature ranking and its agreement with the affected features should be evaluated separately.

\section*{Declaration of competing interest}
The authors declare that they have no known competing financial interests or personal relationships that could have appeared to influence the work reported in this paper.

\section*{Acknowledgments}
This work was supported by grants from the National Natural Science Foundation of China (12601979, 12471467), the Basic Research Program of Jiangsu (BK20260876) and the Postdoctoral Fellowship Program of CPSF (GZC20261661).

\section*{Data availability}
Data used in this paper are publicly available.

\section*{Declaration of generative AI and AI-assisted technologies}
The authors used artificial intelligence (AI) tools to assist in preparing schematic illustrations and refining the language of the manuscript. All results were reviewed and verified by the authors.

\clearpage
\phantomsection
\addcontentsline{toc}{section}{References}
\bibliographystyle{elsarticle-num}
\bibliography{references}

% =========================================================================
% Supplementary material. This section uses the same paper size and running
% page count as the article. S-numbers refer only to the supplement.
% =========================================================================
\clearpage
\shorttitle{Supplementary material}
\begingroup
\definecolor{SIink}{HTML}{203449}
\definecolor{SIsea}{HTML}{00766E}
\setlength{\parindent}{0pt}
\setlength{\parskip}{4pt plus .4pt minus .4pt}
\setlength{\emergencystretch}{2em}
\renewcommand{\arraystretch}{1.18}
\raggedbottom
\newcommand{\SIhead}[2]{%
  \pdfbookmark[2]{#2}{si.section.#1}%
  {\raggedright\sffamily\color{SIink}\Large\bfseries #2\par}\vspace{1mm}}
\newcommand{\SIsub}[1]{\par{\sffamily\color{SIsea}\bfseries #1\par}\nopagebreak}
\newcommand{\SItable}[1]{\noindent\hypertarget{si.tab.#1}{\textbf{Table S#1.}}}

% Supplementary figures have their own counter and PDF destinations.
% Keep the caption style and spacing of the original supplement.
\setcounter{figure}{0}
\renewcommand{\thefigure}{S\arabic{figure}}
\renewcommand{\theHfigure}{supp.\arabic{figure}}
\setlength{\intextsep}{0pt}
% Match the space before figures and avoid adding a baseline after tall boxes.
\AddToHook{env/figure/before}{\par\vspace{\parskip}}
\AddToHook{env/figure/after}{\prevdepth=\baselineskip}
\ExplSyntaxOn
\cs_set_protected:Npn \__make_fig_caption:nn #1#2
  {
    \vspace{2pt}
    \raggedright\normalfont\small
    \textbf{Figure~\thefigure.}~#2\par
  }
\ExplSyntaxOff

\pdfbookmark[1]{Supplementary material}{si.start}
\pdfbookmark[2]{Source annotations, hyperparameter selection and proxy labels}{si.section.1}
\begingroup
\fontsize{9.5}{11}\selectfont
\setlength{\parskip}{3pt plus .25pt minus .2pt}
\setlength{\topsep}{3pt}
\renewcommand{\arraystretch}{1.09}
{\sffamily\color{SIsea}\bfseries SUPPLEMENTARY MATERIAL\par}
{\raggedright\sffamily\color{SIink}\Large\bfseries Mitigating parameter-induced uncertainty in autoencoder-based anomaly explanation\par}\vspace{1mm}
Yafei Shen, Yaning Liu, Zhechen Zhang and Ling Yang

\SIsub{S1. Localization using source annotations and proxy labels}
We calculated average precision (AP) separately for Shapley values and integrated gradients (IG). We refer to the arithmetic mean of the two scores as joint AP. We gave each observation equal weight within a dataset and averaged the scores over ten training seeds. We ordered the seven annotated datasets by the increase in joint validation AP after selecting a common setting for both methods. The last row presents a separate comparison based on proxy labels. We calculated all differences before rounding.

\SItable{1} Joint test AP (\%). Random gives the expected AP of a random ranking for each annotation mask, averaged over cases. Magnitude ranks features by their mean absolute standardized values. Dup duplicates the selected observations without adding noise. The last column gives the difference in joint AP between tuned GA and the conventional AE after screening, with a 95\% interval in percentage points (pp).
\begin{center}\small\setlength{\tabcolsep}{3pt}
\begin{tabular*}{\linewidth}{@{\extracolsep{\fill}}lrrrrrrr@{}}\toprule
Dataset & Random & Magnitude & AE & Default & Dup & Tuned & Change [95\% interval]\\\midrule
MVTec & 8.79 & 6.23 & 7.69 & 7.60 & 7.70 & 9.96 & $+2.27\ [1.28,3.31]$\\
SHAD & 33.63 & 31.66 & 31.73 & 32.40 & 31.67 & 32.91 & $+1.18\ [0.86,1.52]$\\
SMD & 24.17 & 69.77 & 71.80 & 71.63 & 71.64 & 71.28 & $-0.52\ [-1.69,0.47]$\\
Logan & 68.91 & 74.92 & 74.46 & 74.63 & 74.70 & 74.77 & $+0.31\ [-0.07,0.72]$\\
VisA & 0.52 & 0.74 & 0.87 & 0.93 & 0.86 & 0.86 & $-0.01\ [-0.18,0.15]$\\
PhysioMotion & 43.09 & 56.53 & 49.77 & 47.93 & 49.88 & 49.14 & $-0.63\ [-1.08,-0.21]$\\
Flights & 68.27 & 69.07 & 72.22 & 71.35 & 73.01 & 73.35 & $+1.13\ [-0.95,3.71]$\\
\midrule
Paired & 75.00 & 73.79 & 73.96 & 73.93 & 73.95 & 73.94 & $-0.02\ [-0.51,0.52]$\\
\bottomrule\end{tabular*}
\end{center}
\SIsub{S2. Stability of hyperparameter selection}
\SItable{2} Selected hyperparameters and their stability. Share denotes the percentage of perturbed copies in the augmented training set. LGO and Seed give the percentages of searches that retained the original setting when we omitted one validation group or one of the five training seeds, respectively. Improved gives the number of test groups in which joint AP increased after averaging over ten training seeds.
\begin{center}\small\setlength{\tabcolsep}{3pt}
\begin{tabular*}{\linewidth}{@{\extracolsep{\fill}}llrrrrrr@{}}\toprule
Dataset & Group & $f$ & $\sigma$ & Share (\%) & LGO (\%) & Seed (\%) & Improved\\\midrule
MVTec & Image & 1.00 & 0.50 & 50.00 & 100.0 & 100 & 33/42\\
SHAD & Series & 0.60 & 1.00 & 37.50 & 72.7 & 60 & 79/88\\
SMD & Machine & 1.00 & 0.50 & 50.00 & 87.5 & 100 & 6/20\\
Logan & Site-day & 0.60 & 0.50 & 37.50 & 100.0 & 40 & 763/1545\\
VisA & Image & 0.05 & 1.00 & 4.76 & 95.0 & 80 & 18/40\\
PhysioMotion & Subject & 0.15 & 0.05 & 13.04 & 50.0 & 80 & 0/2\\
Flights & Flight ID & 0.05 & 0.05 & 4.76 & 85.7 & 60 & 9/14\\
\midrule
Paired & Recording & 0.35 & 1.00 & 25.93 & 88.9 & 60 & 3/10\\
\bottomrule\end{tabular*}
\end{center}
The training observations and screening results were fixed throughout. A site-day comprises all observations collected at one station on one day. These analyses quantify the sensitivity of parameter selection to the validation groups and training seeds. They do not account for the selection of datasets.

\SIsub{S3. Localization using proxy labels}
For the Paired task, we used 23 EEG and nine fNIRS recordings from the PhysioNet motion artifact dataset. We calculated the logarithm of the signal standard deviation for each sensor in one-second windows. A trigger distinguished motion from rest. When the ratio of the larger to the smaller acceleration variability exceeded 1.5, we assigned the proxy label to the sensor with greater variability. Neither acceleration nor the trigger was used as an input. The validation and test sets comprised 1,872 and 2,049 windows, respectively. The proxy indicates motion and does not constitute an independent expert assessment of sensor involvement.
\newpage
\endgroup
\SIhead{2}{Sensitivity to Gaussian noise on synthetic data}
\begin{figure}[pos=H]
  \centering
  \hypertarget{si.fig.1}{}%
  \includegraphics[width=.894\linewidth]{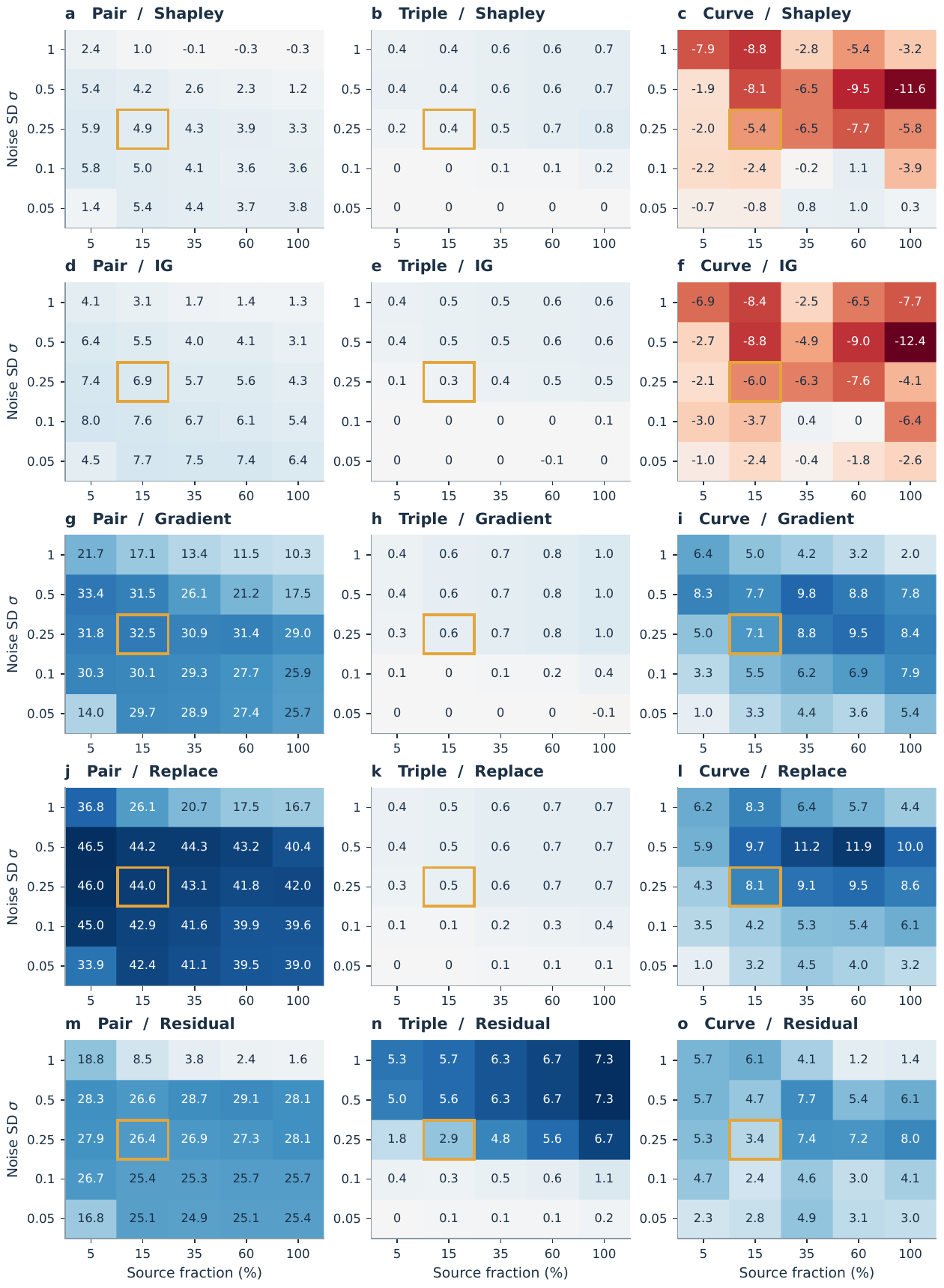}
  \caption{Difference in Hit@1 (pp) between GA and Dup at each sampling fraction. We used the first eight paired runs for each setting. The box indicates the default setting. At a given sampling fraction, GA and Dup add the same number of observations and perform the same number of parameter updates.}
  \label{fig:S1}
\end{figure}
\newpage
\SIhead{3}{Additional explanation methods and perturbations}
\begin{figure}[pos=H]
  \centering
  \hypertarget{si.fig.2}{}%
  \includegraphics[width=.80\linewidth]{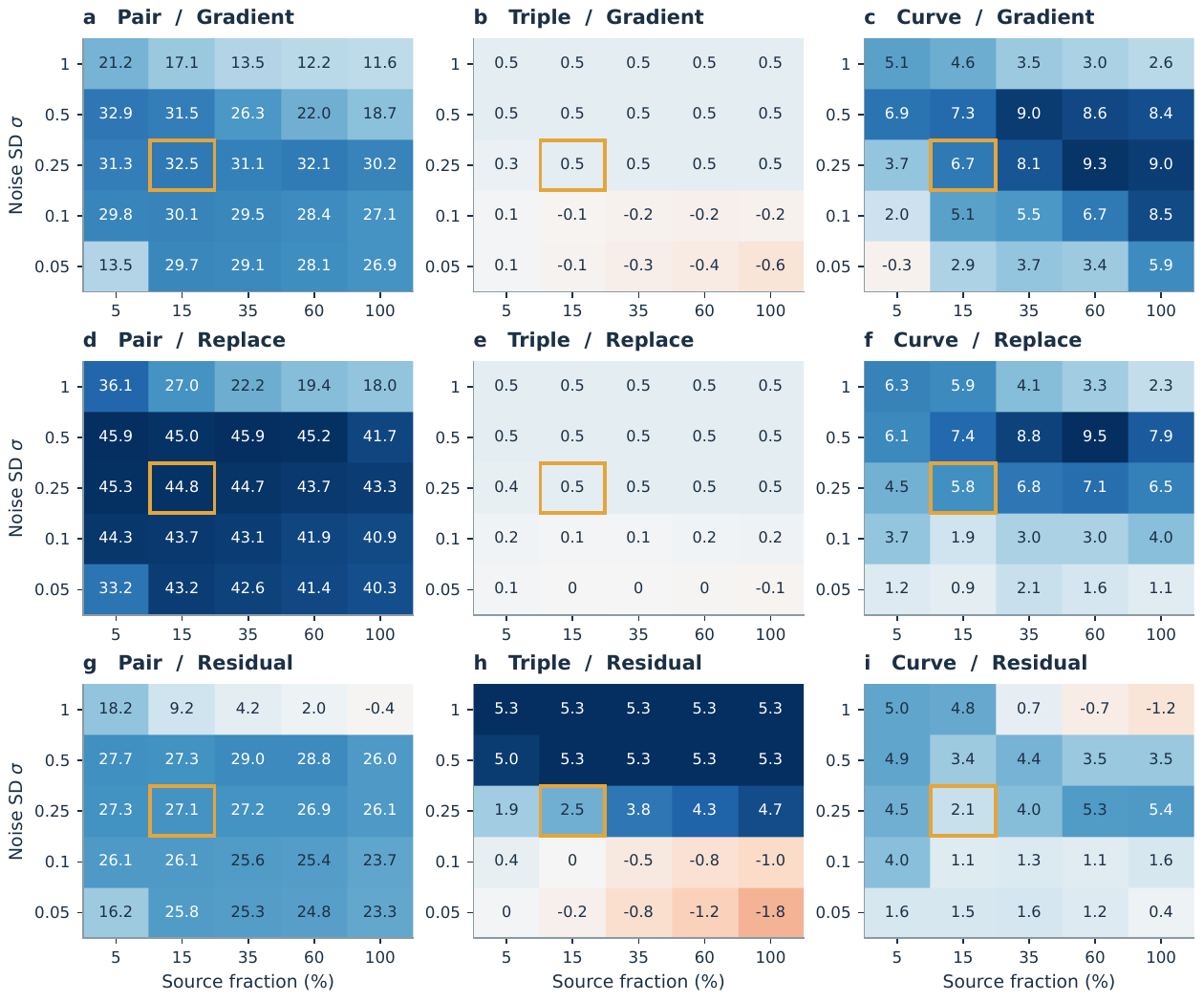}
  \caption{Change in Hit@1 (pp) relative to conventional AE training for Gradient, Replace and Residual. The panels in each column share a color scale.}
  \label{fig:S2}
\end{figure}
\vfill
\begin{figure}[pos=H]
  \centering
  \hypertarget{si.fig.3}{}%
  \includegraphics[width=.83\linewidth]{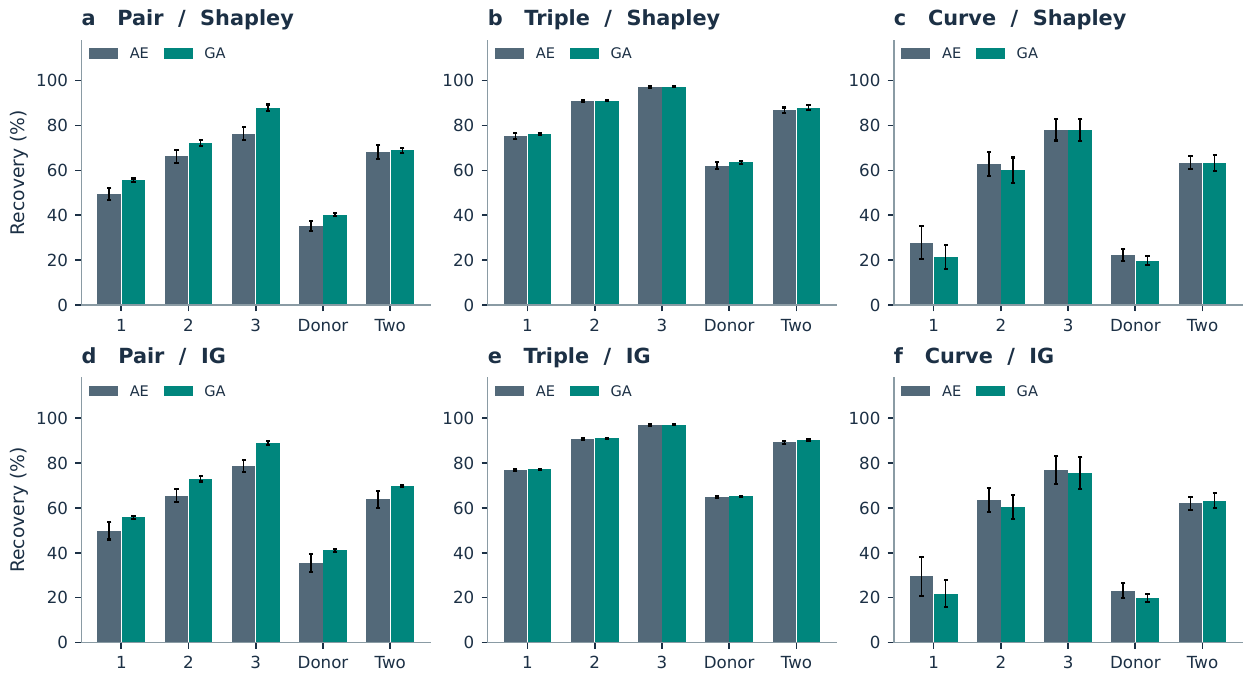}
  \caption{Localization accuracy for perturbations of one, two or three training standard deviations, replacement by a value from another observation and simultaneous changes in two features. We used Hit@1 for changes in one feature and Recall@2 for changes in two features.}
  \label{fig:S3}
\end{figure}
\newpage
\SIhead{4}{Error propagation, stability and network architecture}
\begin{figure}[pos=H]
  \centering
  \hypertarget{si.fig.4}{}%
  \includegraphics[width=.84\linewidth]{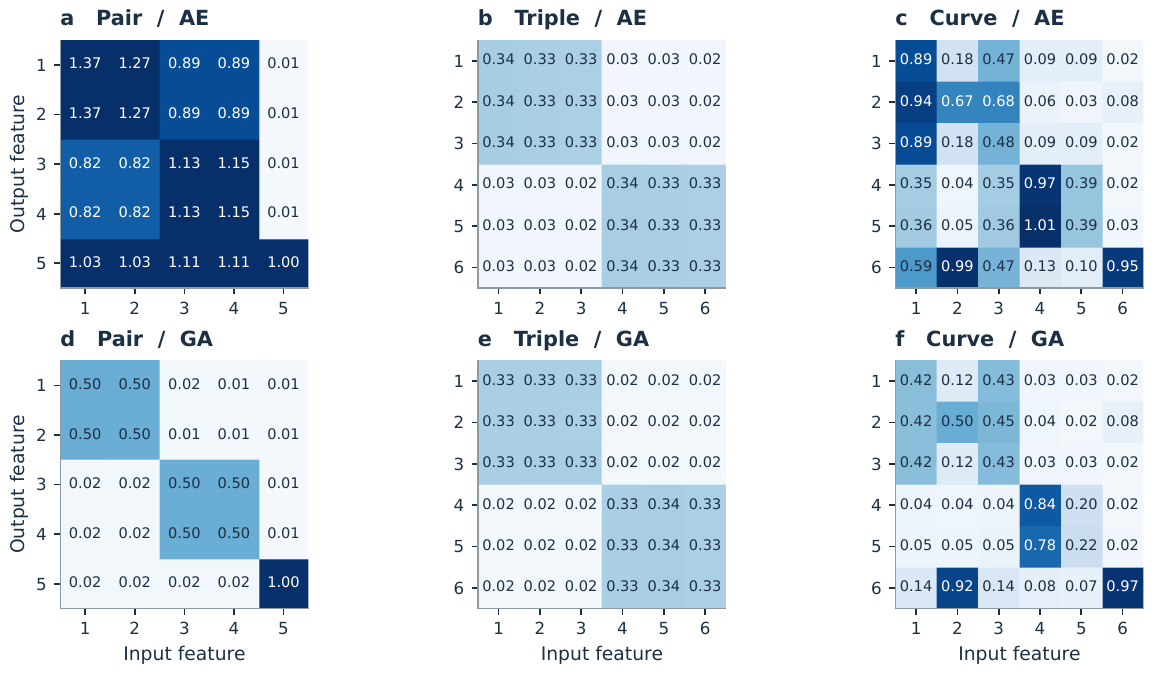}
  \caption{Absolute values of the entries of the reconstruction Jacobian, averaged over unperturbed test observations and 20 training runs. Rows and columns correspond to output and input features, respectively. The upper limit of the color scale is one.}
  \label{fig:S4}
\end{figure}
\vfill
\begin{figure}[pos=H]
  \centering
  \hypertarget{si.fig.5}{}%
  \includegraphics[width=.92\linewidth]{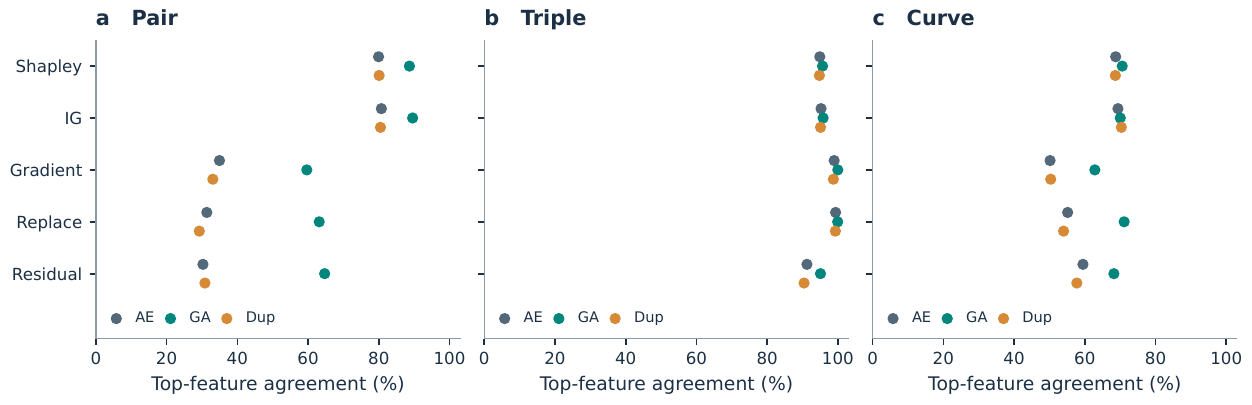}
  \caption{Proportion of pairs of training runs that ranked the same feature first for a given synthetic observation. We assigned fractional credit when several features shared the highest rank.}
  \label{fig:S5}
\end{figure}
\vfill
\begin{figure}[pos=H]
  \centering
  \hypertarget{si.fig.6}{}%
  \includegraphics[width=.92\linewidth]{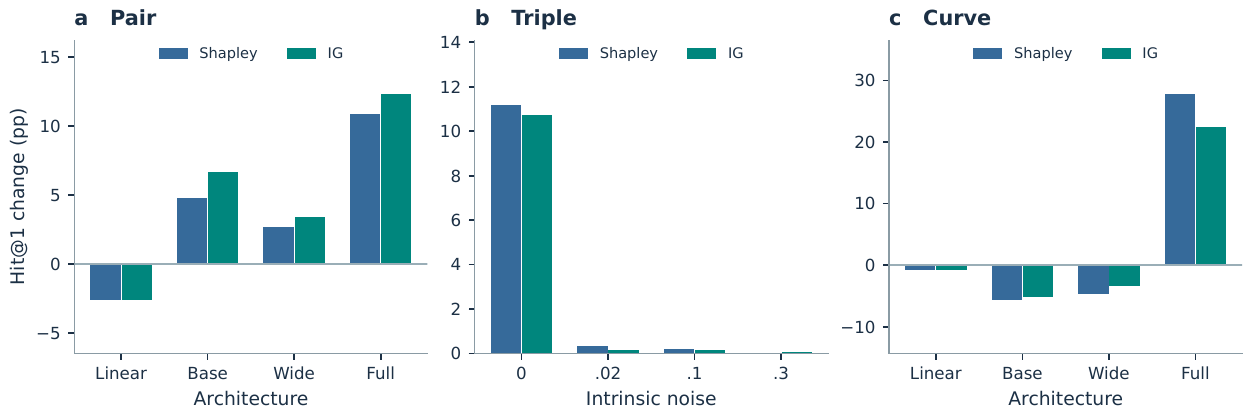}
  \caption{Effect of GA on Hit@1 for different network architectures and noise levels. Full denotes a bottleneck with the same dimension as the input. The middle panel shows the effect of varying the noise level in the generation of Triple.}
  \label{fig:S6}
\end{figure}
\newpage
\SIhead{5}{Hyperparameter selection on real-world datasets}
\begin{figure}[pos=H]
  \centering
  \hypertarget{si.fig.7}{}%
  \includegraphics[width=.98\linewidth]{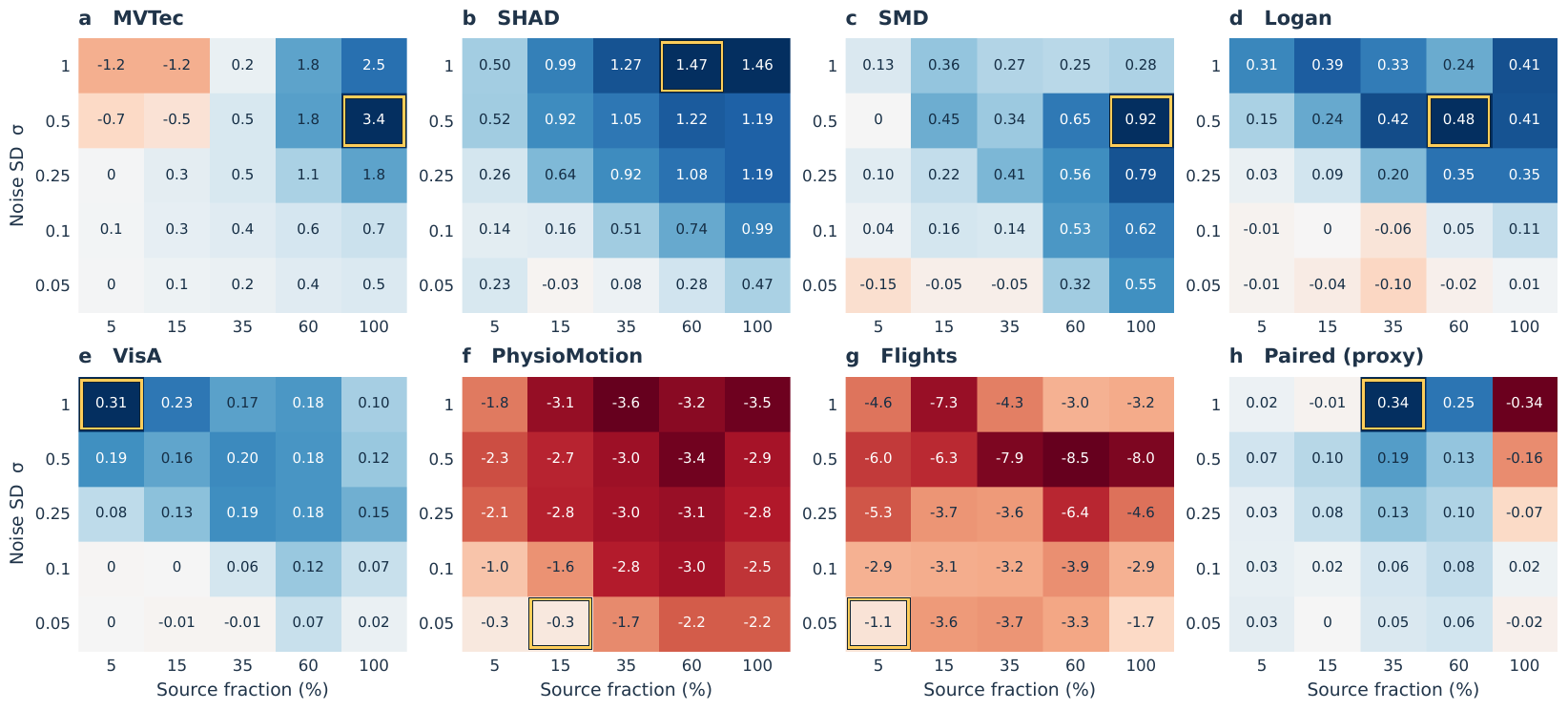}
  \caption{Change in joint validation AP (pp) relative to the conventional AE trained after screening. The gold outline indicates the setting that maximized joint validation AP. The last panel uses proxy labels. Each panel has its own color scale.}
  \label{fig:S7}
\end{figure}
\vfill
\begin{figure}[pos=H]
  \centering
  \hypertarget{si.fig.8}{}%
  \includegraphics[width=.96\linewidth]{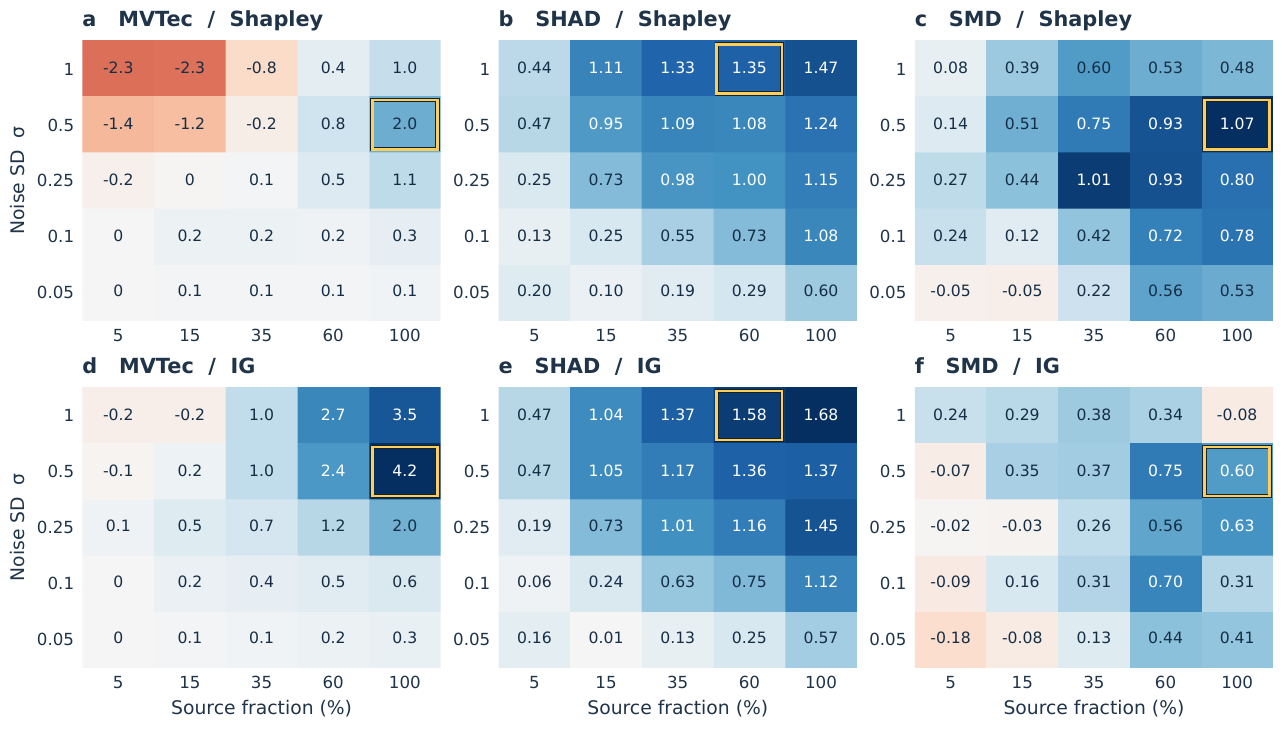}
  \caption{Difference in validation AP between GA and Dup at the same sampling fraction. The outlines indicate the settings selected by maximizing joint AP. The panels in each column share a color scale.}
  \label{fig:S8}
\end{figure}
\vfill
\SIsub{Interpretation of the hyperparameters}
The vertical axis represents the standard deviation of the noise added to each eligible feature after scaling. The horizontal axis represents the fraction of observations selected for augmentation. For example, $f=0.60$ corresponds to 60 copies per 100 original observations. These copies constitute 37.5\% of the augmented training set. GA and Dup use the same number of updates at each sampling fraction.
\newpage
\SIhead{6}{Additional datasets without feature annotations}
\begin{figure}[pos=H]
  \centering
  \hypertarget{si.fig.9}{}%
  \includegraphics[width=.96\linewidth]{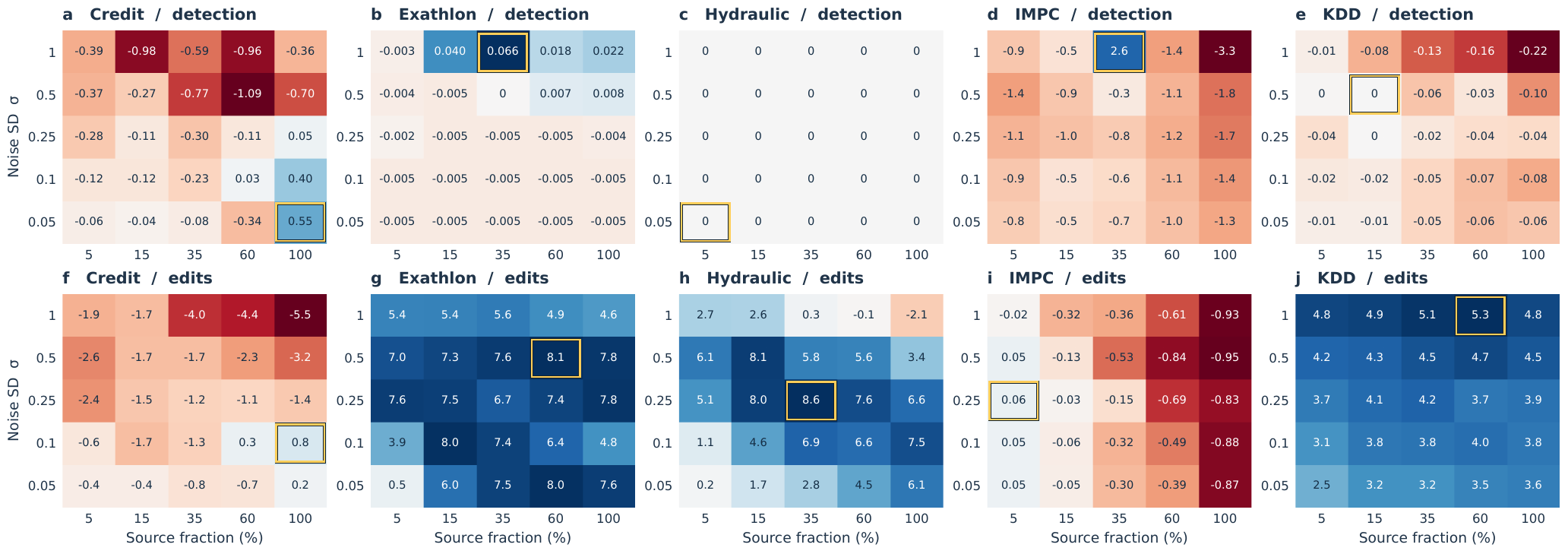}
  \caption{Change in validation performance (pp) relative to the conventional AE trained after screening. The upper row shows AUROC for classifying observations, and the lower row shows joint AP for locating perturbed features. We selected the hyperparameters independently for each panel. The color scales vary across panels.}
  \label{fig:S9}
\end{figure}
\SIsub{Classification of individual observations}
\SItable{3} Mean test AUROC (\%) on the five additional datasets. We selected the hyperparameters using validation AUROC. When all settings gave the same result, we report the first setting in the grid.
\begin{center}\small
\begin{tabular*}{\linewidth}{@{\extracolsep{\fill}}lrrrrrrr@{}}\toprule
Dataset & Validation & Test & $f$ & $\sigma$ & AE & Dup & Tuned\\\midrule
Credit & 37974 & 75949 & 1.00 & 0.05 & 92.19 & 92.14 & 92.11\\
Exathlon & 978 & 1958 & 0.35 & 1.00 & 73.49 & 73.49 & 73.49\\
Hydraulic & 352 & 706 & 0.05 & 0.05 & 100.00 & 100.00 & 100.00\\
IMPC & 58 & 117 & 0.35 & 1.00 & 30.51 & 30.28 & 34.26\\
KDD & 25106 & 50215 & 0.15 & 0.50 & 97.98 & 97.98 & 97.93\\
\bottomrule\end{tabular*}
\end{center}
We used credit card transactions, two Exathlon traces from App1, stable hydraulic cycles, mouse genotype groups from IMPC and the deduplicated 10\% KDD simulated traffic data. We assigned the first third of the original evaluation observations in each class to validation and the remainder to testing. For credit card transactions, we instead used the first third in chronological order for validation. The two Exathlon partitions contain data from the same incident. In IMPC, the label denotes the genotype group and does not establish that an individual mouse is anomalous.
\SIsub{Localization of controlled perturbations}
\par\SItable{4} Joint test AP (\%) for identifying a feature shifted by two training standard deviations. We generated separate perturbations for validation and testing and selected the hyperparameters using joint validation AP independently of Table~\supptabref{3}.
\begin{center}\small
\begin{tabular*}{\linewidth}{@{\extracolsep{\fill}}lrrrrrrr@{}}\toprule
Dataset & Validation & Test & $f$ & $\sigma$ & AE & Dup & Tuned\\\midrule
Credit & 116 & 232 & 1.00 & 0.10 & 61.87 & 60.89 & 60.75\\
Exathlon & 128 & 256 & 0.60 & 0.50 & 28.51 & 28.38 & 36.82\\
Hydraulic & 68 & 136 & 0.35 & 0.25 & 52.50 & 52.63 & 54.66\\
IMPC & 36 & 72 & 0.05 & 0.25 & 80.56 & 80.62 & 80.58\\
KDD & 136 & 272 & 0.60 & 1.00 & 65.93 & 65.54 & 72.11\\
\bottomrule\end{tabular*}
\end{center}
For each feature, we sampled four validation and eight test observations without replacement and balanced the direction of the shift. Within a partition, we could use the same observation for different features. As there was one perturbed feature per case, AP equaled its reciprocal rank in the absence of ties. The target was the feature altered experimentally. The analysis provides no information about the cause of a naturally occurring anomaly.
\newpage
\SIhead{7}{Comparison of explanation methods and training runs}
\begin{figure}[pos=H]
  \centering
  \hypertarget{si.fig.10}{}%
  \includegraphics[width=.92\linewidth]{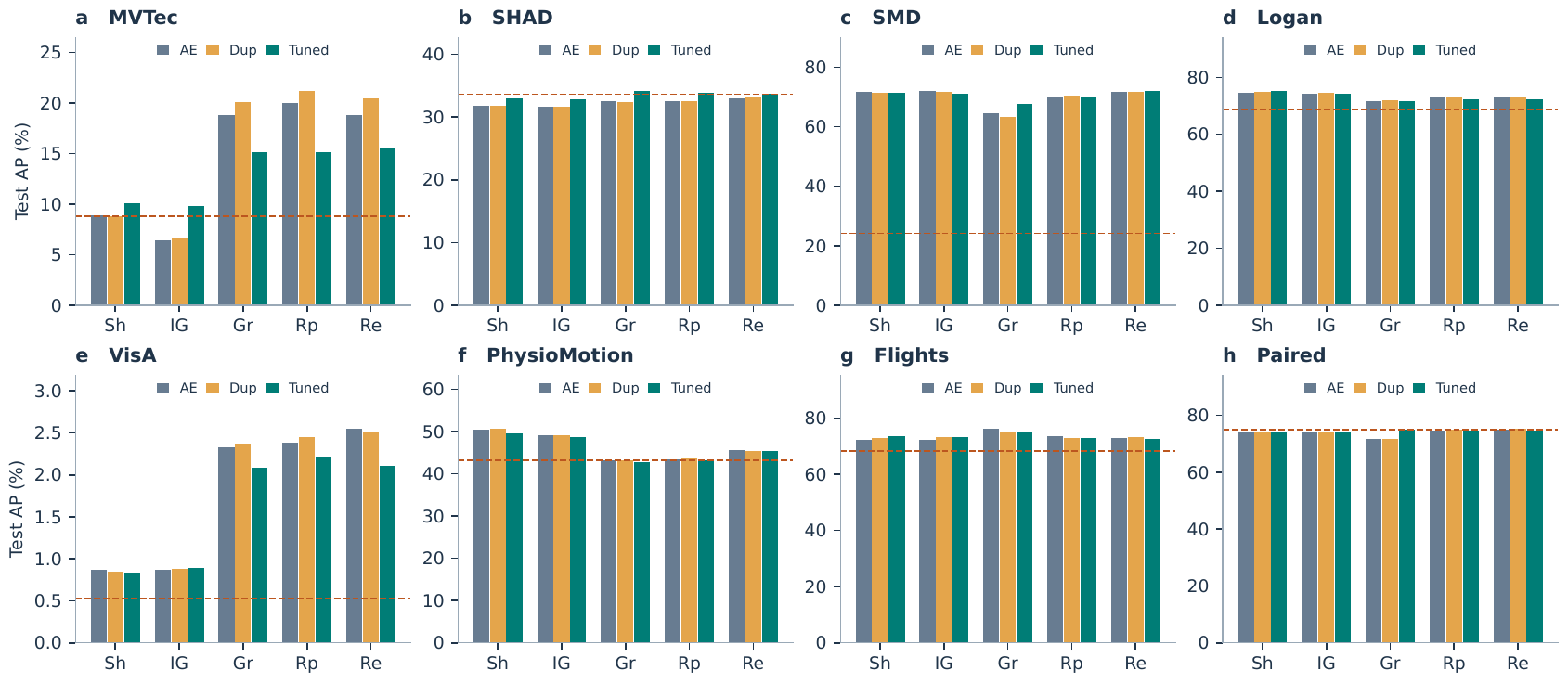}
  \caption{Test AP for Shapley values (Sh), integrated gradients (IG), Gradient (Gr), Replace (Rp) and Residual (Re). The dashed line indicates the expected AP of a random ranking averaged over the annotation masks. Paired uses proxy labels.}
  \label{fig:S10}
\end{figure}
\vfill
\begin{figure}[pos=H]
  \centering
  \hypertarget{si.fig.11}{}%
  \includegraphics[width=.92\linewidth]{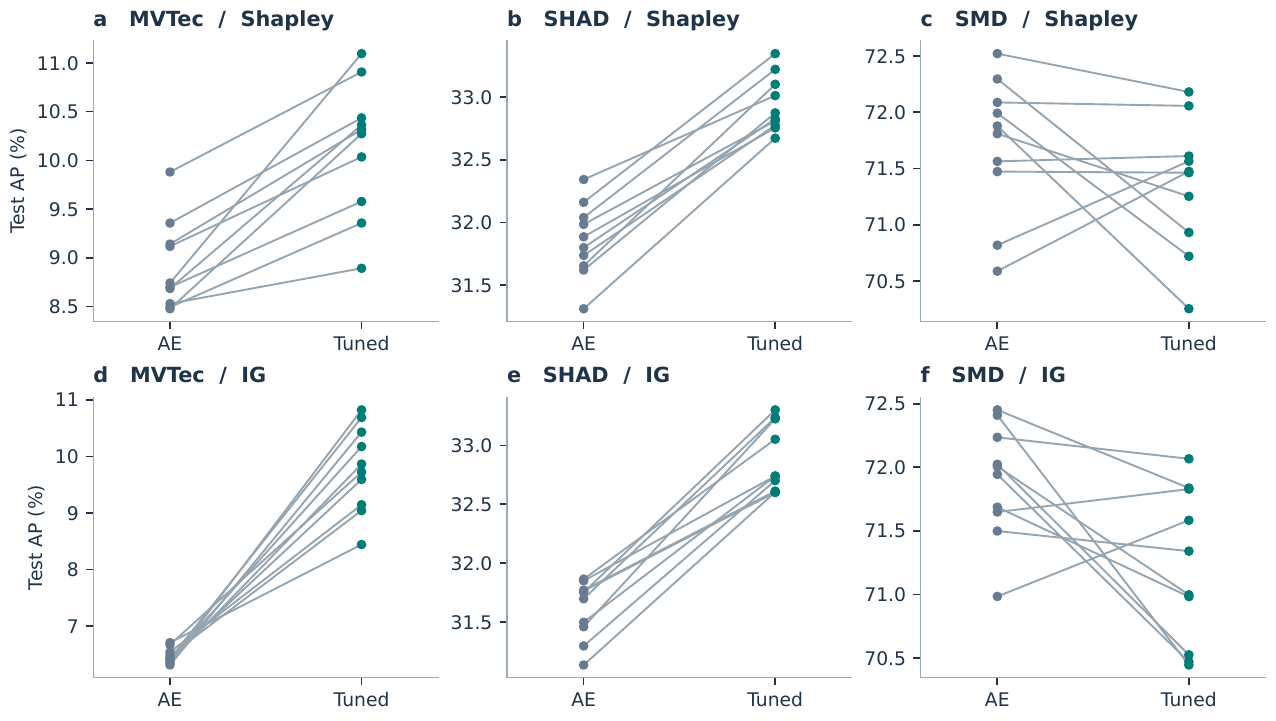}
  \caption{Each line connects the results for a conventional AE and an AE trained with tuned GA. Both models used the same initial weights and the same screened observations before augmentation. The scales differ across panels to show variability across runs.}
  \label{fig:S11}
\end{figure}
\vfill
We evaluated localization on all annotated cases before applying a detection threshold. For each model, we also calculated the proportion of scores above the 95th percentile of its calibration scores. For images and time series, we averaged these proportions over patches or sampled time points. The resulting proportions quantify detection at the patch or time-point level. They cannot be interpreted as sensitivity for an entire image or series. For ties at first place, the main synthetic analyses used fractional credit. The original measured-data analyses used the first maximizing index for Hit@1 and agreement. The extended analyses used fractional credit for Hit@1 and the first maximizing index for agreement.
\newpage
\SIhead{8}{Reconstruction sensitivity and numerical accuracy}
\begin{figure}[pos=H]
  \centering
  \hypertarget{si.fig.12}{}%
  \includegraphics[width=.97\linewidth]{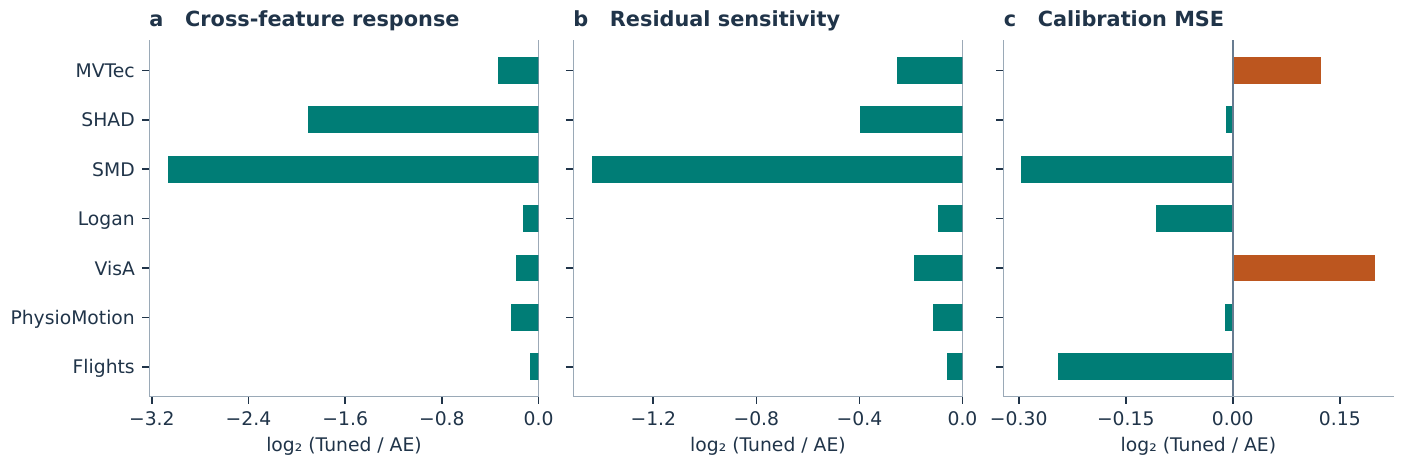}
  \caption{Log ratios of the mean calibration measures for tuned GA to those for the conventional AE. Negative values indicate a reduction. The cross-feature response measures the squared off-diagonal entries of the reconstruction Jacobian. Residual sensitivity is the squared Frobenius norm of the residual Jacobian divided by the input dimension.}
  \label{fig:S12}
\end{figure}
\SIsub{Reconstruction errors and derivatives}
\SItable{5} Calibration results averaged with equal weight per model. $Q$ measures the off-diagonal response of the reconstruction function, and $R$ includes the diagonal terms of the residual Jacobian. We computed MSE on all calibration observations and estimated the derivative measures using up to 64 equally spaced observations per model.
\begin{center}\small
\begin{tabular*}{\linewidth}{@{\extracolsep{\fill}}lrrrrrr@{}}\toprule
 & \multicolumn{2}{c}{$Q$} & \multicolumn{2}{c}{$R$}&\multicolumn{2}{c}{MSE}\\
\cmidrule(lr){2-3}\cmidrule(lr){4-5}\cmidrule(lr){6-7}
Dataset & AE & Tuned & AE & Tuned & AE & Tuned\\\midrule
MVTec & 0.2574 & 0.2046 & 0.9051 & 0.7592 & 0.0072 & 0.0079\\
SHAD & 0.3958 & 0.1054 & 1.2464 & 0.9466 & 0.2043 & 0.2030\\
SMD & 1.0618 & 0.1267 & 1.6015 & 0.5908 & 0.1643 & 0.1338\\
Logan & 0.1974 & 0.1810 & 0.7106 & 0.6650 & 1.4024 & 1.3012\\
VisA & 0.4307 & 0.3779 & 1.0648 & 0.9333 & 0.0130 & 0.0149\\
PhysioMotion & 0.3535 & 0.3023 & 0.7337 & 0.6778 & 0.0957 & 0.0949\\
Flights & 0.3599 & 0.3430 & 0.7496 & 0.7192 & 0.0228 & 0.0192\\
\bottomrule\end{tabular*}
\end{center}
\SIsub{Sensitivity to numerical approximation}
\SItable{6} Change in mean AP (pp) when increasing the number of feature orderings from 16 to 64 for Shapley values and the number of integration points from 64 to 256 for IG. MAE denotes the mean absolute difference in AP across individual cases. We used the first three paired training seeds.
\begin{center}\small
\begin{tabular*}{\linewidth}{@{\extracolsep{\fill}}llrrrr@{}}\toprule
Dataset & Fit & Shapley change & Shapley MAE & IG change & IG MAE\\\midrule
MVTec & AE & 0.0874 & 0.1634 & 0.0001 & 0.0001\\
MVTec & Tuned & 0.0685 & 0.1206 & 0.0003 & 0.0003\\
SHAD & AE & 0.0138 & 0.3343 & -0.0001 & 0.0019\\
SHAD & Tuned & 0.0145 & 0.1921 & 0.0001 & 0.0023\\
SMD & AE & 0.0617 & 1.1807 & 0.0000 & 0.0000\\
SMD & Tuned & -0.1635 & 0.7493 & 0.0003 & 0.0003\\
\bottomrule\end{tabular*}
\end{center}
In a post hoc analysis of SHAD, we replaced \texttt{objects\_missing\_count} with its training mean at all sampled time points while keeping the fitted AE and the annotations fixed. Although this feature frequently ranked first, the largest absolute change in mean AP was only 0.04 pp across the two training procedures and the two attribution methods.

\newpage
\SIhead{9}{Performance across the extended comparison}
\SItable{7} Joint AP (\%) at the fixed augmentation setting of $f=0.15$ and $\sigma=0.25$. The three blocks cover simulated benchmarks, controlled alterations to measurements, and tasks with supplied annotations or quality labels. The final columns show paired differences in pp with descriptive 95\% intervals. Values with magnitude below 0.005 pp round to zero.
\begin{center}\footnotesize\setlength{\tabcolsep}{1.8pt}
\begin{tabular*}{\linewidth}{@{\extracolsep{\fill}}lrrrrrrr@{}}\toprule
Benchmark & Seeds & Cases & AE & Dup & GA & GA $-$ AE & GA $-$ Dup\\\midrule
cellWise & 20 & 4,186 & 88.08 & 88.04 & 88.04 & $-0.04\;[-0.10, 0.02]$ & $0.00\;[-0.03, 0.03]$ \\
HiCS & 20 & 1,309 & 51.58 & 51.98 & 51.98 & $+0.41\;[0.18, 0.62]$ & $0.00\;[-0.08, 0.08]$ \\
Random SCM & 20 & 4,800 & 91.55 & 91.45 & 91.45 & $-0.10\;[-0.30, 0.10]$ & $0.00\;[-0.18, 0.18]$ \\
CATS v2 & 20 & 200 & 33.86 & 31.87 & 31.03 & $-2.83\;[-4.45, -1.62]$ & $-0.84\;[-1.62, -0.05]$ \\
SRB & 20 & 26 & 56.04 & 55.71 & 55.81 & $-0.23\;[-3.03, 2.72]$ & $+0.10\;[-2.61, 2.72]$ \\
Eyecandies & 20 & 240 & 3.19 & 3.21 & 3.50 & $+0.30\;[0.22, 0.40]$ & $+0.29\;[0.21, 0.37]$ \\
\midrule
Wine Quality & 10 & 2,096 & 39.99 & 39.85 & 39.64 & $-0.35\;[-0.72, -0.03]$ & $-0.21\;[-0.62, 0.04]$ \\
Smart Factory (HRSS) & 10 & 600 & 72.49 & 72.27 & 74.12 & $+1.63\;[0.90, 2.43]$ & $+1.84\;[1.32, 2.43]$ \\
Parkinsons Telemonitoring & 10 & 1,536 & 51.98 & 51.80 & 54.40 & $+2.42\;[1.43, 3.50]$ & $+2.60\;[1.61, 3.69]$ \\
WDBC & 10 & 140 & 48.25 & 48.70 & 46.45 & $-1.80\;[-4.24, 0.53]$ & $-2.25\;[-4.65, 0.07]$ \\
Cardiotocography & 10 & 628 & 24.79 & 24.33 & 27.19 & $+2.40\;[0.90, 3.97]$ & $+2.86\;[1.95, 3.92]$ \\
Hydraulics & 10 & 600 & 90.45 & 89.99 & 94.56 & $+4.11\;[2.37, 6.21]$ & $+4.57\;[2.71, 6.70]$ \\
\midrule
oddwater & 10 & 1,225 & 38.48 & 38.85 & 38.86 & $+0.38\;[-0.91, 1.14]$ & $+0.01\;[-0.94, 0.67]$ \\
ECGAssess & 10 & 126 & 85.21 & 85.20 & 85.26 & $+0.05\;[-0.61, 0.61]$ & $+0.06\;[-0.57, 0.58]$ \\
ESA-AD M1 & 10 & 53 & 33.67 & 33.62 & 34.32 & $+0.65\;[-0.22, 1.57]$ & $+0.70\;[0.01, 1.49]$ \\
CSU ROSS & 10 & 596 & 47.76 & 48.49 & 46.60 & $-1.16\;[-2.41, 0.18]$ & $-1.89\;[-3.25, -0.85]$ \\
PTB-XL & 10 & 406 & 52.28 & 52.58 & 52.34 & $+0.06\;[-0.12, 0.28]$ & $-0.24\;[-0.55, 0.02]$ \\
Raha Movies & 10 & 23 & 71.10 & 69.79 & 69.84 & $-1.26\;[-3.78, 0.85]$ & $+0.05\;[-0.87, 0.89]$ \\
Brain MRI & 10 & 40 & 55.33 & 55.34 & 55.72 & $+0.39\;[-0.08, 0.83]$ & $+0.39\;[0.05, 0.72]$ \\
Retina OCT & 10 & 40 & 33.30 & 33.34 & 33.50 & $+0.19\;[0.04, 0.36]$ & $+0.16\;[0.05, 0.27]$ \\
Liver CT (ROI) & 10 & 40 & 11.11 & 11.31 & 10.33 & $-0.78\;[-2.00, 0.11]$ & $-0.98\;[-2.38, 0.10]$ \\
MVTec LOCO & 10 & 150 & 4.66 & 4.65 & 4.90 & $+0.24\;[0.13, 0.37]$ & $+0.25\;[0.15, 0.37]$ \\

\bottomrule\end{tabular*}
\end{center}
\SIsub{Selection of the four signal experiments}
At the default setting, the largest increases in joint AP over AE occurred on the hydraulic data, speech recordings from participants with Parkinson's disease, cardiotocography and Smart Factory. On each task, GA also outperformed Dup by more than one percentage point. We selected these four tasks after examining the results. The intervals are conditional on the data partitions and screening results, with no adjustment for this selection. CATS v2 showed the largest decrease relative to AE. Performance also decreased on Wine Quality and WDBC, both of which involved controlled perturbations.

\SIsub{Units and weighting}
For each task, we averaged the AP scores for Shapley values and IG. For tasks with several components, we gave the components equal weight, except for SRB, for which we gave the events equal weight. We obtained intervals from 3,000 paired resamples of training seeds and evaluation groups. As one observation may give rise to multiple cases and the definition of the target varies among tasks, we compared methods within each row and did not pool cases across tasks.

\SIsub{Scope of the comparisons}
HiCS uses the single-subspace condition. CATS v2 and SRB use the onset condition. The speech and CTG targets identify differences between paired records. Smart Factory uses newly generated masks on HRSS. PTB-XL labels indicate technical signal noise. The three BMAD image tasks use subsets of 40 slices each, and liver CT uses an approximate region of interest. MVTec LOCO covers the first 30 structural-defect images per category. The separate MVTec AD bottle task uses its own training set and defect masks.
\newpage
\SIhead{10}{Test results for each explanation method}
\SItable{8} Mean AP and sample standard deviation (\%) over ten paired seeds. Fixed GA uses $f=0.15$ and $\sigma=0.25$. The duplication fraction matches the validation-selected GA setting. The last column compares tuned GA with AE in pp, calculated before rounding. The first three tasks are ordered by validation gain on source annotations. The remaining tasks are ordered by fixed-setting test gain on injected changes.
\begin{center}\small\renewcommand{\arraystretch}{1.05}\setlength{\tabcolsep}{1.4pt}
\begin{tabular*}{\linewidth}{@{\extracolsep{\fill}}llrrrrr@{}}\toprule
Task & Rule & AE & Fixed GA & Dup & Tuned GA & Change \\\midrule
MVTec (bottle) & Shapley & $8.91\pm0.46$ & $8.43\pm0.44$ & $8.83\pm0.53$ & $10.13\pm0.68$ & $+1.21$ \\
 & IG & $6.47\pm0.13$ & $6.77\pm0.15$ & $6.58\pm0.10$ & $9.79\pm0.77$ & $+3.33$ \\
 & Gradient & $18.79\pm0.47$ & $17.29\pm0.42$ & $20.07\pm0.39$ & $15.13\pm0.24$ & $-3.66$ \\
 & Replace & $19.95\pm0.55$ & $17.77\pm0.56$ & $21.15\pm0.36$ & $15.10\pm0.23$ & $-4.85$ \\
 & Residual & $18.84\pm0.35$ & $18.32\pm0.32$ & $20.50\pm0.37$ & $15.58\pm0.30$ & $-3.26$ \\
\midrule
SHAD & Shapley & $31.85\pm0.30$ & $32.45\pm0.25$ & $31.76\pm0.27$ & $32.94\pm0.22$ & $+1.09$ \\
 & IG & $31.61\pm0.25$ & $32.35\pm0.27$ & $31.58\pm0.27$ & $32.88\pm0.29$ & $+1.27$ \\
 & Gradient & $32.59\pm0.53$ & $33.50\pm0.65$ & $32.41\pm0.45$ & $34.09\pm0.70$ & $+1.50$ \\
 & Replace & $32.58\pm0.74$ & $33.25\pm0.62$ & $32.48\pm0.55$ & $33.89\pm0.65$ & $+1.30$ \\
 & Residual & $33.02\pm0.82$ & $33.32\pm0.63$ & $33.14\pm0.77$ & $33.69\pm0.68$ & $+0.67$ \\
\midrule
SMD & Shapley & $71.70\pm0.61$ & $71.62\pm0.43$ & $71.46\pm0.54$ & $71.35\pm0.59$ & $-0.35$ \\
 & IG & $71.89\pm0.45$ & $71.65\pm0.41$ & $71.82\pm0.58$ & $71.21\pm0.61$ & $-0.68$ \\
 & Gradient & $64.52\pm0.64$ & $67.04\pm0.70$ & $63.28\pm0.48$ & $67.65\pm0.66$ & $+3.13$ \\
 & Replace & $70.24\pm0.81$ & $70.27\pm0.46$ & $70.35\pm0.77$ & $70.04\pm0.62$ & $-0.20$ \\
 & Residual & $71.82\pm0.60$ & $71.92\pm0.50$ & $71.76\pm0.64$ & $71.91\pm0.72$ & $+0.09$ \\
\midrule
Hydraulics & Shapley & $91.11\pm1.78$ & $95.49\pm1.28$ & $90.03\pm1.62$ & $96.25\pm0.37$ & $+5.14$ \\
 & IG & $89.79\pm2.01$ & $93.63\pm1.22$ & $89.38\pm1.48$ & $95.22\pm0.72$ & $+5.42$ \\
 & Gradient & $98.80\pm0.66$ & $99.12\pm0.39$ & $97.73\pm1.23$ & $99.03\pm0.60$ & $+0.23$ \\
 & Replace & $99.49\pm0.25$ & $99.36\pm0.21$ & $98.89\pm0.73$ & $99.42\pm0.29$ & $-0.07$ \\
 & Residual & $96.97\pm1.74$ & $98.40\pm0.91$ & $95.92\pm1.99$ & $98.68\pm1.23$ & $+1.71$ \\
\midrule
Speech & Shapley & $50.21\pm3.06$ & $54.12\pm2.03$ & $50.74\pm3.26$ & $55.66\pm2.08$ & $+5.45$ \\
 & IG & $53.74\pm1.69$ & $54.68\pm1.73$ & $55.27\pm1.94$ & $55.77\pm2.09$ & $+2.02$ \\
 & Gradient & $61.13\pm3.23$ & $60.94\pm2.81$ & $63.31\pm3.81$ & $62.97\pm3.10$ & $+1.84$ \\
 & Replace & $57.80\pm3.54$ & $58.57\pm2.78$ & $59.53\pm4.05$ & $61.01\pm2.75$ & $+3.21$ \\
 & Residual & $53.13\pm2.73$ & $57.10\pm2.64$ & $55.38\pm3.56$ & $59.66\pm2.86$ & $+6.53$ \\
\midrule
CTG & Shapley & $25.22\pm2.21$ & $27.23\pm1.58$ & $25.94\pm1.66$ & $28.07\pm1.63$ & $+2.85$ \\
 & IG & $24.36\pm2.67$ & $27.15\pm1.44$ & $25.91\pm2.02$ & $28.88\pm1.72$ & $+4.52$ \\
 & Gradient & $30.45\pm1.93$ & $32.00\pm2.30$ & $32.78\pm1.85$ & $33.04\pm2.26$ & $+2.59$ \\
 & Replace & $31.38\pm1.96$ & $32.57\pm1.99$ & $34.10\pm2.39$ & $34.35\pm1.94$ & $+2.97$ \\
 & Residual & $34.06\pm1.65$ & $33.54\pm1.49$ & $35.63\pm1.38$ & $34.96\pm1.93$ & $+0.89$ \\
\midrule
Smart Factory & Shapley & $73.59\pm1.80$ & $74.94\pm1.11$ & $71.33\pm1.91$ & $77.51\pm0.46$ & $+3.92$ \\
 & IG & $71.39\pm1.92$ & $73.29\pm1.25$ & $69.86\pm2.53$ & $77.50\pm0.46$ & $+6.12$ \\
 & Gradient & $80.64\pm1.23$ & $82.23\pm0.83$ & $79.25\pm0.93$ & $76.20\pm1.20$ & $-4.44$ \\
 & Replace & $81.18\pm1.05$ & $82.58\pm0.90$ & $81.23\pm0.94$ & $76.42\pm0.87$ & $-4.77$ \\
 & Residual & $77.75\pm1.31$ & $79.66\pm0.93$ & $76.94\pm1.84$ & $75.22\pm0.89$ & $-2.53$ \\
\bottomrule\end{tabular*}\end{center}
\SIsub{Interpretation}
We selected the parameters by maximizing the mean validation AP of Shapley values and IG, then applied Gradient, Replace and Residual to the same models without further tuning. The effect of GA depended on the explanation method. On Smart Factory, for instance, tuning increased AP relative to AE for both Shapley values and IG but reduced AP for the other three methods.
\newpage
\SIhead{11}{Selection and repeated evaluation on measured signals}
\SItable{9} Sensitivity to validation composition. $W$ counts the positive-noise settings that exceeded the conventional AE among 25 candidates. Val. and LGO give gains over AE on the full validation set and on held-out validation groups (pp). Same gives the number of omitted groups for which the remaining groups selected the full-set setting.
\begin{center}\small
\begin{tabular*}{\linewidth}{@{\extracolsep{\fill}}lrrrrrrr@{}}\toprule
Task & Cases & Groups & $f_D,\sigma_D$ & $W$ & Val. & LGO & Same\\\midrule
Hydraulics & 240 & 12 & 0.60, 0.25 & 25 & $+5.88$ & $+5.69$ & 10/12 \\
Speech & 288 & 4 & 1.00, 0.25 & 19 & $+1.20$ & $-0.09$ & 0/4 \\
CTG & 284 & 23 & 1.00, 0.25 & 19 & $+4.49$ & $+4.49$ & 23/23 \\
Smart Factory & 200 & 10 & 1.00, 1.00 & 20 & $+5.27$ & $+4.01$ & 7/10 \\
\bottomrule\end{tabular*}\end{center}
\SItable{10} Repeated evaluation of default GA. The five columns show joint AP differences relative to AE (pp). The last two columns are unweighted means of the differences relative to AE and matched Dup across the same five evaluations.
\begin{center}\small\setlength{\tabcolsep}{2pt}
\begin{tabular*}{\linewidth}{@{\extracolsep{\fill}}lrrrrrrr@{}}\toprule
Evaluation & 1 & 2 & 3 & 4 & 5 & vs.\ AE & vs.\ Dup\\\midrule
Hydraulic blocks & $+4.06$ & $+3.99$ & $+5.34$ & $+2.70$ & $+2.77$ & $+3.77$ & $+4.01$ \\
Speech participants & $+1.11$ & $+2.47$ & $+1.29$ & $+1.32$ & $+1.14$ & $+1.47$ & $+1.43$ \\
CTG files & $+2.22$ & $+0.13$ & $+2.21$ & $+2.07$ & $+1.17$ & $+1.56$ & $+1.48$ \\
Factory, Gaussian & $+1.47$ & $+1.35$ & $+1.52$ & $+1.60$ & $+1.41$ & $+1.47$ & $+1.71$ \\
Factory, uniform & $+1.51$ & $+1.48$ & $+1.37$ & $+1.40$ & $+1.43$ & $+1.44$ & $+1.72$ \\
\bottomrule\end{tabular*}\end{center}
\SIsub{Resampling and repeated splits}
We repartitioned participants in speech and source files in CTG into five folds. Each fold used a new training set, screening step, calibration set and pairs of edited records. Hydraulic blocks were stratified by cooler state, with ten test blocks per stratum and partial overlap in the last split. For the factory data, we held the fitted networks and underlying test rows fixed. We drew new field masks and added independent Gaussian or uniform changes with the same variance. In standardized coordinates, the distributions were $\mathcal N(0,9)$ and $\mathcal U[-3\sqrt{3},3\sqrt{3}]$.

\SIsub{Paired contrasts between types of edits}
Let $d_{si}(a)$ be the difference in joint AP between default GA and AE for training seed $s$ and source record $i$ under edit $a$. We calculated $d_{si}(a)-d_{si}(b)$ before resampling. We then resampled the ten seeds and the complete source groups independently with replacement, retaining all paired records in each selected group. Each of the 3,000 draws used identical weights for both types of edit. The interval endpoints are empirical percentiles. The speech contrast favored single over family exchanges in all eight participants. The hydraulic contrast favored offsets over drift in 20 of 30 blocks.

\SIsub{Training and measurement details}
The screening seeds were 9203 for the original annotated and shifted-feature tasks and 20261221 for the extended comparison. We used seeds 0--4 for validation and 0--9 for the final measured-data comparisons. Scaling parameters were fixed from the unscreened training data. For CTG, the perturbed coordinates were AC, FM, UC, DL, DP, MSTV and MLTV. The DS column was constant during training. For hydraulics we excluded the virtual channels CE, CP and SE in the experiment with 14 physical sensors. The earlier experiment used all 17 channel means with stable cycles at full cooler efficiency as the reference.
\SIsub{Within-participant exchanges over five folds}
In the five test folds, the increase in joint AP over AE ranged from 3.53 to 5.43 pp (mean 4.43 pp) for exchanges of a single measure. For exchanges of an entire group of measures, joint AP decreased by 0.49 to 2.37 pp (mean decrease 1.50 pp). Each fold estimate was averaged over ten paired seeds. Both types of exchange contributed equally to each participant's score. The aggregate score therefore obscures the opposite effects of GA on the two types of exchange.
\par
\endgroup
\end{document}